\documentclass{article}
\usepackage[T1]{fontenc}
\usepackage[main, final]{neurips_2026}

\usepackage{graphicx}
\usepackage{booktabs}
\usepackage{amsmath,amssymb}
\usepackage{amsthm}
\usepackage{mathtools}

\usepackage{multirow}
\usepackage{xcolor}
\usepackage{colortbl}
\usepackage{arydshln}
\usepackage{enumitem}
\usepackage{nicefrac}
\usepackage[ruled,vlined,linesnumbered]{algorithm2e}
\usepackage{bm}
\usepackage{subcaption}
\usepackage[colorlinks,citecolor=eccvblue]{hyperref}
\usepackage{wrapfig}
\usepackage{caption}
\definecolor{eccvblue}{RGB}{0,81,158}
\definecolor{hlrow}{RGB}{232,240,254}
\definecolor{rowsep}{HTML}{CCCCCC}
\definecolor{symyes}{HTML}{2E7D32}
\definecolor{sympart}{HTML}{E65100}
\definecolor{symno}{HTML}{B71C1C}

\newcommand{\tv}{\bm{\tau}}
\newcommand{\norm}[1]{\left\|#1\right\|}

\newcommand{\frob}{\mathrm{F}}
\newcommand{\methodname}{PSA}
\newcommand{\methodG}{PSA-G}
\newcommand{\methodD}{PSA-D}
\newcommand{\R}{\mathbb{R}}
\newcommand{\thetapre}{\bm{\theta}_{\mathrm{pre}}}
\newcommand{\thetai}{\bm{\theta}_i}

\title{Merging RLVR-Trained Experts via Policy-Shift-Guided Spectral Alignment
}

\author{%
  Geeho Kim$^{1}$\thanks{Equal Contribution} \And
  Minsik Choi$^{2,4}$\footnotemark[1] \And
  Kyle Min$^{5}$ \And
  Young Geun Kim$^{4}$\thanks{Corresponding Authors} \And
  Bohyung Han$^{1,3}$\footnotemark[2] \AND
  \mdseries
  $^{1}$ECE \& $^{3}$IPAI, Seoul National University \qquad
  $^{2}$FuriosaAI \qquad
  $^{4}$Korea University \qquad
  $^{5}$Oracle \\
  \texttt{\{snow1234, bhhan\}@snu.ac.kr} \qquad
  \texttt{\{mszzang2002, younggeun\_kim\}@korea.ac.kr}
}

\begin{document}

\maketitle

\begin{abstract}

We propose Policy-Shift-Guided Spectral Alignment (\methodname{}), a novel model-merging framework for experts independently post-trained using reinforcement learning with verifiable rewards (RLVR).
It consolidates these experts into a single model without joint retraining.
We first show that existing merging methods fail to preserve RLVR-acquired behaviors by attenuating expert--base log-probability shifts at token positions where an expert diverges from the base model.
To address this limitation, \methodname{} formulates a low-rank projection objective that preserves layer outputs along rollout trajectories, identifying expert subspaces active at reasoning-pivotal tokens.
Specifically, it constructs a policy-shift-weighted Gram matrix using token-level log-probability differences and uses this matrix to guide the low-rank truncation of each expert update.
\methodname{} also polar-orthogonalizes the truncated bases across experts to reduce cross-expert conflict and rescales each retained update to the Frobenius norm of its original task vector before aggregation.
Across five Qwen2.5-7B and three Qwen3-1.7B RLVR experts, \methodname{} outperforms existing merging techniques in macro-averaged performance across benchmarks, while retaining expert-induced token-level policy shifts.

\end{abstract}

\section{Introduction}
\label{sec:intro}

Reinforcement learning with verifiable rewards (RLVR) is increasingly producing task-specialized language models for reasoning, coding, tool use, and long-horizon interaction~\citep{shao2024deepseekmath,wang2025co,qian2025toolrl,qin2025learn,yu2025memagent}.
However, serving separate checkpoints incurs high memory and routing overheads while preventing cross-expert capability fusion.
Joint multi-task RLVR requires full access to task environments and demands costly retraining as expert pools evolve.
Model merging provides a practical, retraining-free alternative by consolidating same-base RLVR experts into a single model without access to their original reward environments or additional gradient updates.

Most existing merging methods rely on task-vector statistics to determine how expert updates should be combined.
These approaches generally fall into two categories.
{Coordinate-wise methods} operate on individual matrix entries using linear addition~\citep{ilharco2022editing}, sign-conflict resolution~\citep{yadav2023ties}, stochastic sparsification~\citep{yu2024language}, or magnitude-based partitioning and rescaling~\citep{yuan2026behavior}.
Because these methods process individual scalar parameters independently, they ignore layer-wise update geometry.
To address this limitation, {spectral methods} operate directly on the singular subspaces of layer-wise task vectors.
TSV~\citep{gargiulo2025task} truncates task vectors and polar-aligns retained bases, STAR~\citep{lee2025star} rescales top singular components, and Iso-CTS~\citep{marczak2025no} separates common from task-specific subspaces.
Both paradigms assume that static parameter statistics, such as weight magnitudes or singular values, directly dictate an update's behavioral impact.

However, this assumption does not hold for RLVR updates.
While supervised fine-tuning aligns updates with dominant singular directions, RLVR updates lie outside these directions, within low-curvature, spectrum-preserving subspaces~\citep{zhu2025path}.
Recent work indicates that RLVR updates induce log-probability shifts localized to a sparse set of reasoning-pivotal tokens on identical prefixes~\citep{huang2026direction}.
Evaluating these shifts across rollouts generated by the base model, we find that existing merging methods fail to preserve the expert--base log-probability differences at pivotal reasoning tokens.
The merged model's policy collapses back to that of the base model.

\begin{figure*}[t]
    \centering
    \includegraphics[width=\linewidth]{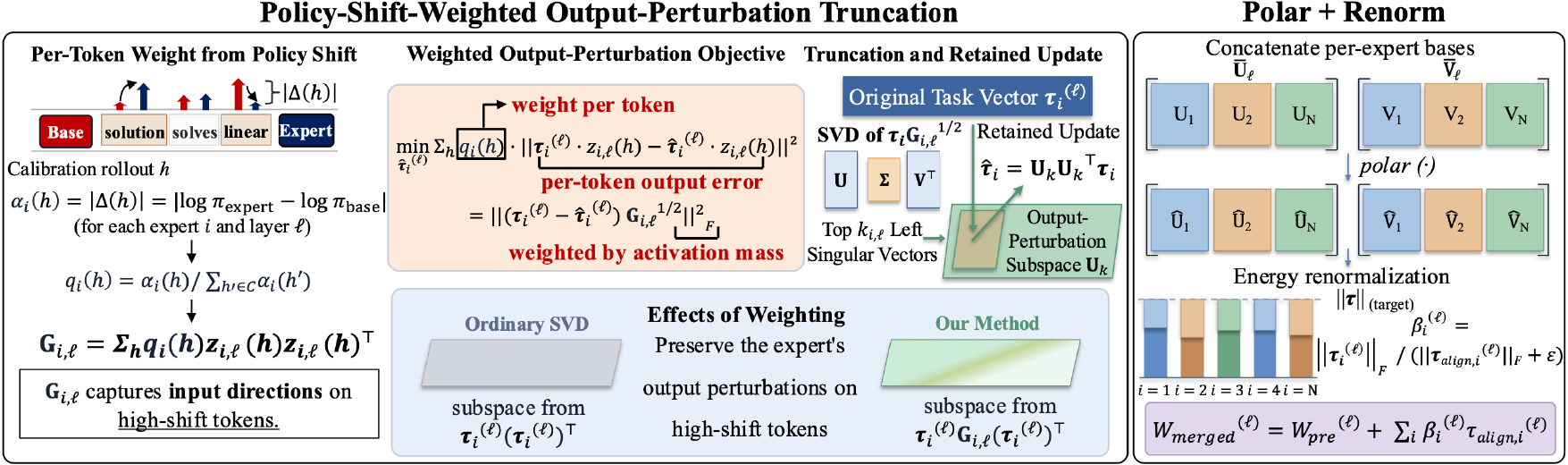}
    \caption{
    \textbf{\methodname{} pipeline.}
    \methodname{} scores tokens by the magnitude of the expert--base log-probability difference $|\Delta_i(h)|$ under the same prefix.
    It uses these weights to form a policy-shift-weighted activation Gram matrix $\mathbf{G}_{i,\ell}$ that captures input directions at high-shift tokens.
    The low-rank truncation selects a rank-$k_{i,\ell}$ subspace $\mathbf{U}_{i,\ell,k}$ that preserves the expert's output perturbations on those tokens.
    The retained bases are polar-aligned across experts, and $\beta_i^{(\ell)}$ restores each expert's Frobenius scale.
    }
    \label{fig:ktpolar_overview}
    \vspace{-0.5cm}
\end{figure*}

To preserve these token-level policy shifts, we propose Policy-Shift-Guided Spectral Alignment (\methodname{}), a calibration-based merging framework.
\methodname{} shifts the low-rank approximation target from unweighted parameter energy to policy-shift-weighted layer-output reconstruction.
As shown in Figure~\ref{fig:ktpolar_overview}, \methodname{} first generates calibration rollouts using the shared base model and computes expert--base log-probability differences under the same prefix.
The magnitude of each difference serves as a token-level weight, quantifying how strongly the expert policy deviates from the base policy at each trajectory step.
For each layer, \methodname{} aggregates the token activations using these weights to form a policy-shift-weighted Gram matrix.
This matrix guides the truncation of each expert update to retain the directions that best reproduce layer-output perturbations at pivotal tokens.
Finally, \methodname{} polar-aligns the low-rank bases across experts to mitigate inter-expert interference and rescales each truncated update to the Frobenius norm of its original task vector to compensate for truncation-induced norm shrinkage.
Extensive evaluations across five Qwen2.5-7B and three Qwen3-1.7B RLVR experts demonstrate that \methodname{} achieves higher overall task-average performance than representative parameter-level, spectral, and RLVR-specific merging baselines.

Our main contributions are:

\begin{itemize}[label=\textbullet, itemsep=5pt]

    \item We show that existing model-merging methods fail to preserve expert--base log-probability shifts at token positions where an expert diverges from the shared base, shifting the merged model's behavior back toward that of the base model.

    \item We propose a novel merging framework for RLVR post-trained experts that formulates low-rank truncation as behavior-weighted layer-output reconstruction.
    We derive an exact full-Gram solution alongside a scalable diagonal variant and integrate both with cross-expert polar alignment and norm rescaling.

    \item We evaluate \methodname{} across five Qwen2.5-7B and three Qwen3-1.7B RLVR post-trained experts, demonstrating that it achieves the highest overall task-average performance among the compared merging methods while retaining token-level expert policy shifts.

\end{itemize}

\section{Preliminaries}
\label{sec:background}

\paragraph{RLVR post-training}
\label{sec:rlvr}

We address the problem of merging experts obtained by RLVR post-training from the same pretrained model.
RLVR incentivizes reasoning capabilities by optimizing for verifiable outcome rewards---such as answer correctness or execution success---over generated rollouts \citep{shao2024deepseekmath, yu2025dapo}.
Recent work~\citep{huang2026direction,zhu2025path} shows that this outcome-driven objective makes RLVR updates sparse and directional at the token level.
These studies measure this directional behavior by comparing the log-probabilities assigned by the expert and pretrained models to the same sampled token under the same prefix.
Let $\mathcal{C}$ denote the sampled token instances in rollouts.
For each token instance indexed by $h \in \mathcal{C}$, let $v_h$ be the sampled token and $v_{<h}$ its causal prefix.
For expert $i$, the signed log-probability difference between the expert and pretrained models is
\begin{equation}
  \Delta_i(v_h \mid v_{<h})
  \;\coloneqq\;
  \log\pi_{\thetai}(v_h\mid v_{<h})
  -
  \log\pi_{\thetapre}(v_h\mid v_{<h}).
  \label{eq:prelim-logprob-diff}
\end{equation}
For brevity, we write $\Delta_i(h) \coloneqq \Delta_i(v_h \mid v_{<h})$ for $h \in \mathcal{C}$.
The magnitude of this difference quantifies the intensity of the policy shift, indicating how strongly the expert deviates from the pretrained model at that specific token.
\citet{huang2026direction} show that log-probability differences reveal the direction of RLVR's token-level policy shifts, whereas entropy and KL divergence mainly measure their magnitude.
Their selective token-replacement experiment further shows that sampled token instances with large $|\Delta_i(h)|$ mark cases where RLVR strongly changes the base policy.
In this work, we use the linear-map input states at these sampled token instances to guide the merge toward preserving task-specific RLVR behavior.

\paragraph{Model merging}
\label{sec:bg-notation}

When merging multiple experts into a single generalist model, the standard paradigm is to linearly combine their parameter-space updates, known as task vectors.
Let $\thetapre$ be a pretrained model and let $\{\thetai\}_{i=1}^{N}$ be experts obtained by RLVR post-training from it.
For a matrix-valued layer $\ell$, let $\mathbf{W}_{\mathrm{pre}}^{(\ell)}$ and $\mathbf{W}_{i}^{(\ell)}$ denote the pretrained and expert weights.
We define the layer-wise task vector of expert $i$ as

\begin{equation}
  \tv_i^{(\ell)}
  \;\coloneqq\;
  \mathbf{W}_i^{(\ell)} - \mathbf{W}_{\mathrm{pre}}^{(\ell)}
  \in \R^{R \times C},
  \label{eq:task-vector}
\end{equation}
where the goal is to synthesize a merged update $\tv_{\mathrm{merged}}^{(\ell)}$ such that $\mathbf{W}_{\mathrm{merged}}^{(\ell)}=\mathbf{W}_{\mathrm{pre}}^{(\ell)}+\tv_{\mathrm{merged}}^{(\ell)}$.
Beyond direct parameter combination, spectral methods apply singular value decomposition (SVD) to each $\tv_i^{(\ell)}$ and retain only its top-$k$ singular directions before aggregating across experts~\citep{gargiulo2025task,lee2025star,marczak2025no}.
We refer to this top-$k$ retention step as low-rank truncation, which suppresses small components and reduces inter-expert directional interference at merge time.
To connect the task vectors $\tv_i^{(\ell)}$ to token-level behavior, we view each as a linear map from layer inputs to layer-output perturbations.
For a layer input state $\bm z\in\R^C$, the expert update changes the layer output by $\tv_i^{(\ell)}\bm z\in\R^R$.
This input-output view allows merging to preserve the perturbations that the expert induces on token prefixes where the log-probability difference in Eq.~\eqref{eq:prelim-logprob-diff} is large.

  \section{Policy-Shift-Guided Spectral Alignment}
  \label{sec:proposed_method}

  This section begins by showing that existing merging methods often fail to preserve the sparse, token-level policy shifts that characterize RLVR experts~(Section~\ref{sec:token_logprob_preservation}).
  To preserve these shifts, we introduce Policy-Shift-Guided Spectral Alignment (\methodname{}), a three-stage merging method that converts these token-level policy-shift signals into a layer-wise spectral objective.
  First (Section~\ref{sec:activation_weighted_svd}), \methodname{} scores calibration rollout tokens by the magnitude of expert-vs-base policy shifts and uses the resulting weighted linear-map input states to define a layer-wise activation Gram matrix.
  Second (also Section~\ref{sec:activation_weighted_svd}), it solves the resulting weighted low-rank approximation problem so that truncation preserves the subspace spanned by output perturbations at high-shift tokens.
  Third (Section~\ref{sec:ktpolar-polar}), it applies cross-expert polar alignment to orthogonalize the retained bases and resolve directional conflicts among the independently truncated experts.
  It then applies energy renormalization to restore each expert's scale before final aggregation.
  This weighted truncation criterion contrasts with ordinary SVD, which retains directions based only on their unweighted parameter energy.
  Algorithm~\ref{alg:ktpolar} gives the full procedure.

  \subsection{Preservation of token-level policy shifts under merging}\label{sec:token_logprob_preservation}

\begin{figure}[t]
  \centering
  \includegraphics[width=1.0\linewidth]{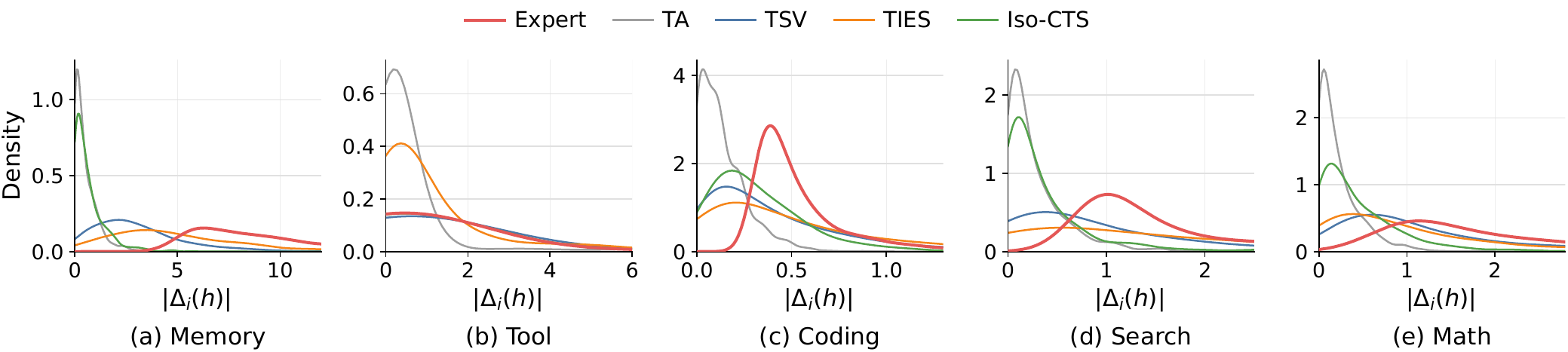}
  \caption{\textbf{Existing merging methods fail to preserve experts' token-level policy shifts.}
  Kernel density estimates of $|\Delta_i(h)|$ over the top 5\% of token positions ranked by the expert-vs-base absolute log-probability difference for each task.
  For merged models, $|\Delta_i(h)|$ is recomputed against the same base model at the same tokens and prefixes.}
  \label{fig:token_logp_kde}
  \end{figure}

  Section~\ref{sec:rlvr} characterizes token-level log-probability differences as a policy-shift signal for RLVR experts.
  We evaluate whether models produced by existing SFT-based merging methods retain this signal after merging.
  For each task, we first sample rollout sequences from the base model on the task queries.
  We then teacher-force the same generated tokens through the base model and the corresponding expert to obtain their per-token log-probabilities.
  For each token position indexed by $h$, we compute the magnitude of the policy shift $|\Delta_i(h)|$.
  We rank token positions by the absolute difference $|\Delta_i(h)|$ and retain the top $5\%$ of positions.
  Holding these token positions and prefixes fixed, we replace the expert with each merged model and recompute the magnitude of the policy shift relative to the base model.
  Figure~\ref{fig:token_logp_kde} compares the resulting $|\Delta_i(h)|$ distributions for the expert and merged models.
  The results show that each task expert induces large policy shifts on these base-sampled tokens, with the strongest shift observed for the memory expert.
  These token-level shifts arise from the expert's output perturbations on the corresponding prefixes.
  An effective merging method must preserve these output perturbations.
  An analysis of calibration trajectories split by correctness (Figure~\ref{fig:policy_shift_correctness_kde} in~Appendix~\ref{app:policy_shift_analysis}) provides further evidence that the magnitude of the policy shift is task-relevant: on incorrect memory trajectories, the expert suppresses base-sampled tokens more strongly than on correct ones.
  In contrast, models produced by existing SFT-based merging techniques fail to retain these token-level shifts: their distributions remain concentrated near zero rather than matching the expert's distribution.
  Since these methods mainly target parameter-level criteria---such as element-wise sign consistency~\citep{yadav2023ties,yu2024language} or global task-vector geometry~\citep{gargiulo2025task,marczak2025no}---they can fail to fully preserve RLVR's token-level policy shifts.

  \subsection{Policy-shift-weighted output-perturbation truncation (\textsc{PS-SVD})}
  \label{sec:activation_weighted_svd}

  The truncation step should preserve the expert's output perturbations on the prefixes of these high-shift tokens.
  For expert $i$ and layer $\ell$, let $\mathcal{C}$ be the set of sampled calibration token instances.
  Each token instance $h\in\mathcal{C}$ has weight $\alpha_i(h)=|\Delta_i(h)|$, the magnitude of the expert-vs-base policy shift at that token.
  Let $\bm{z}_{i,\ell}(h)\in\R^C$ be the input to the layer-$\ell$ linear map (with output dimension $R$) at the same token instance.
  The task vector $\tv_i^{(\ell)}$ changes that layer output by $\tv_i^{(\ell)}\bm{z}_{i,\ell}(h)$.
  We therefore choose the rank-$k_{i,\ell}$ approximation that preserves these output changes, giving greater weight to errors at token instances where the expert deviates more from the base model.
  The rank $k_{i,\ell}$ is chosen from an energy budget $\eta_E$ with the shared energy-threshold adjustment described in Appendix~\ref{app:algorithm}.
  Assume $\sum_{h\in\mathcal{C}}\alpha_i(h)>0$ and define
  $q_i(h)=\alpha_i(h)/\sum_{h'\in\mathcal{C}}\alpha_i(h')$.
  The resulting objective is
  \begin{equation}
    \begin{aligned}
    \min_{\mathrm{rank}(\hat{\tv})\le k_{i,\ell}}
    &\sum_{h\in\mathcal{C}} q_i(h)
    \left\|
    \tv_i^{(\ell)}\bm{z}_{i,\ell}(h)
    -
    \hat{\tv}\bm{z}_{i,\ell}(h)
    \right\|_2^2 \\
    &=
    \min_{\mathrm{rank}(\hat{\tv})\le k_{i,\ell}}
    \sum_{h\in\mathcal{C}} q_i(h)
    \left\|
    \mathbf{E}\bm{z}_{i,\ell}(h)
    \right\|_2^2 \\
    &=
    \min_{\mathrm{rank}(\hat{\tv})\le k_{i,\ell}}
    \mathrm{tr}\!\left(
    \mathbf{E}\mathbf{G}_{i,\ell}\mathbf{E}^{\top}
    \right)
    =
    \min_{\mathrm{rank}(\hat{\tv})\le k_{i,\ell}}
    \left\|
    \mathbf{E}\mathbf{G}_{i,\ell}^{1/2}
    \right\|_\frob^2 ,
    \end{aligned}
    \label{eq:activation-conditioned-reconstruction}
  \end{equation}
  where $\hat{\tv}$ is the candidate approximation for the fixed expert--layer pair $(i,\ell)$,
  $\mathbf{E}=\tv_i^{(\ell)}-\hat{\tv}$, and
  $\mathbf{G}_{i,\ell}=\sum_{h\in\mathcal{C}} q_i(h)\bm{z}_{i,\ell}(h)\bm{z}_{i,\ell}(h)^\top$ is the policy-shift-weighted Gram matrix of the linear-map inputs.
  Thus, this formulation replaces ordinary SVD's unweighted parameter error with a low-rank objective that evaluates the task-vector error on input directions that occur on prefixes of high-shift tokens.

  \paragraph{Exact truncation via SVD on output perturbations.}
  We can compute the exact solution to Eq.~\eqref{eq:activation-conditioned-reconstruction} directly via a single SVD of the output-perturbation matrix.
  This removes the need to form $\mathbf{G}_{i,\ell}^{1/2}$ and $\mathbf{G}_{i,\ell}^{-1/2}$, which would otherwise incur $O(C^3)$ computational overhead and amplify numerical noise.
  Let $\mathbf{Z}_{q,i,\ell}\in\R^{|\mathcal{C}|\times C}$ stack the weighted linear-map inputs, with rows $\mathbf{Z}_{q,i,\ell}[h,:]=\sqrt{q_i(h)}\,\bm{z}_{i,\ell}(h)^\top$.
  Then $\mathbf{G}_{i,\ell}=\mathbf{Z}_{q,i,\ell}^{\top}\mathbf{Z}_{q,i,\ell}$.
  We define the weighted output-perturbation matrix as
  \begin{equation}
    \mathbf{Y}_{i,\ell}
    \coloneqq
    \tv_i^{(\ell)}\mathbf{Z}_{q,i,\ell}^{\top}
    \in \R^{R\times|\mathcal{C}|},
    \label{eq:implicit-output-matrix}
  \end{equation}
  where each column is the expert's scaled output perturbation on one calibration state.
  The matrix $\mathbf{Y}_{i,\ell}$ has the same left Gram matrix as $\tv_i^{(\ell)}\mathbf{G}_{i,\ell}^{1/2}$:
  \[
    \mathbf{Y}_{i,\ell}\mathbf{Y}_{i,\ell}^{\top}
    =
    \tv_i^{(\ell)}\mathbf{Z}_{q,i,\ell}^{\top}\mathbf{Z}_{q,i,\ell}{\tv_i^{(\ell)}}^{\top}
    =
    \tv_i^{(\ell)}\mathbf{G}_{i,\ell}{\tv_i^{(\ell)}}^{\top}
    =
    \bigl(\tv_i^{(\ell)}\mathbf{G}_{i,\ell}^{1/2}\bigr)\bigl(\tv_i^{(\ell)}\mathbf{G}_{i,\ell}^{1/2}\bigr)^{\top}.
  \]
  Therefore, the required top-$k_{i,\ell}$ left singular subspace can be extracted directly from $\mathbf{Y}_{i,\ell}$:
  \begin{equation}
    \mathbf{U}_{i,\ell,k} = \operatorname{TopLeftSVD}_{k_{i,\ell}}(\mathbf{Y}_{i,\ell}).
    \label{eq:u-from-y}
  \end{equation}
  Because $\mathbf{Y}_{i,\ell}$ and $\tv_i^{(\ell)}\mathbf{G}_{i,\ell}^{1/2}$ share this left Gram matrix, $\mathbf{U}_{i,\ell,k}$ also spans a valid top-$k_{i,\ell}$ left singular subspace of $\tv_i^{(\ell)}\mathbf{G}_{i,\ell}^{1/2}$.
  Using this shared subspace, the retained update $\hat{\tv}_i^{(\ell)}$ is
  \begin{equation}
    \begin{aligned}
    \hat{\tv}_i^{(\ell)}
    &=
    \underbrace{\bigl[\,\mathbf{U}_{i,\ell,k}\mathbf{U}_{i,\ell,k}^{\top}\,\bigl(\tv_i^{(\ell)}\mathbf{G}_{i,\ell}^{1/2}\bigr)\bigr]}_{\text{rank-}k_{i,\ell}\text{ truncation of }\tv_i^{(\ell)}\mathbf{G}_{i,\ell}^{1/2}}
    \;\mathbf{G}_{i,\ell}^{-1/2}
    \\
    &=
    \mathbf{U}_{i,\ell,k}\mathbf{U}_{i,\ell,k}^{\top}\,\tv_i^{(\ell)}\,
    \bigl(\mathbf{G}_{i,\ell}^{1/2}\mathbf{G}_{i,\ell}^{-1/2}\bigr)
    \\
    &=
    \mathbf{U}_{i,\ell,k}\mathbf{U}_{i,\ell,k}^{\top}\tv_i^{(\ell)}.
    \end{aligned}
    \label{eq:metric-cancellation}
  \end{equation}
  The derivation above shows that $\hat{\tv}_i^{(\ell)} = \mathbf{U}_{i,\ell,k}\mathbf{U}_{i,\ell,k}^{\top}\tv_i^{(\ell)}$ in Eq.~\eqref{eq:metric-cancellation} is the exact minimizer of Eq.~\eqref{eq:activation-conditioned-reconstruction}, without requiring $\mathbf{G}_{i,\ell}^{1/2}$ or $\mathbf{G}_{i,\ell}^{-1/2}$.

  \paragraph{Diagonalized variant.}
  Although the implicit SVD on $\mathbf{Y}_{i,\ell}$ avoids constructing $\mathbf{G}_{i,\ell}$, computing the weighted output-perturbation matrix $\mathbf{Y}_{i,\ell} \in \R^{R \times |\mathcal{C}|}$ remains computationally expensive, costing $O(R \cdot C \cdot |\mathcal{C}|)$.
  \methodD{} eliminates this bottleneck, reducing the complexity to a scalable $O(|\mathcal{C}| \cdot C)$ by avoiding the computation of full output perturbations.
  Instead of evaluating the full perturbation $\tv_i^{(\ell)} \bm{z}_{i,\ell}(h) \in \R^R$ for every token, it directly accumulates the per-coordinate diagonal entries of the Gram matrix:
  \begin{equation}
    \omega_{i,\ell}[c]
    \;\coloneqq\;
    \sum_{h\in\mathcal{C}}
    q_i(h)\,\bm z_{i,\ell}(h)[c]^2
    =
    \frac{
      \sum_{h\in\mathcal{C}}
      \alpha_i(h)\,\bm z_{i,\ell}(h)[c]^2
    }{
      \sum_{h\in\mathcal{C}}\alpha_i(h)
    }.
    \label{eq:bg-column-importance}
  \end{equation}
  Stacking these per-coordinate values gives $\boldsymbol{\omega}_{i,\ell}=(\omega_{i,\ell}[1],\dots,\omega_{i,\ell}[C])\in\R^C$, so $\mathbf{D}_{i,\ell}=\mathrm{diag}(\boldsymbol{\omega}_{i,\ell})=\mathrm{diag}(\mathbf{G}_{i,\ell})$.
  Substituting $\mathbf{D}_{i,\ell}$ for $\mathbf{G}_{i,\ell}$ in Eq.~\eqref{eq:activation-conditioned-reconstruction} yields the diagonal low-rank objective:
  \begin{equation}
    \hat{\tv}_i^{(\ell)}
    \;\coloneqq\;
    \underset{\mathrm{rank}(\hat{\tv}) \le k_{i,\ell}}{\arg\min}
    \bigl\|(\tv_i^{(\ell)}-\hat{\tv})\mathbf{D}_{i,\ell}^{1/2}\bigr\|_\frob^2 .
    \label{eq:kt-trunc-objective-topdown}
  \end{equation}
  Because $\mathbf{D}_{i,\ell}$ is diagonal, Eq.~\eqref{eq:kt-trunc-objective-topdown} reduces to an ordinary truncated SVD on the column-scaled task vector $\tv_i^{(\ell)}\mathbf{D}_{i,\ell}^{1/2}$, followed by right multiplication by $\mathbf{D}_{i,\ell}^{-1/2}$ to undo the column scaling.
  A coordinate that is inactive on all calibration tokens has $\omega_{i,\ell}[c]=0$.
  We therefore apply the element-wise floor $\omega_{i,\ell}[c]\gets\max(\omega_{i,\ell}[c],\epsilon_0)$ with $\epsilon_0=10^{-2}$, so that $\mathbf{D}_{i,\ell}\succeq\epsilon_0\mathbf{I}\succ 0$ and $\mathbf{D}_{i,\ell}^{-1/2}$ is well defined.
  Thus, \methodD{} is a computationally efficient approximation to the exact full-Gram truncation in \methodG{}.

  \subsection{Polar-aligned merging with energy renormalization}
  \label{sec:ktpolar-polar}

  After the policy-shift-weighted truncation of Section~\ref{sec:activation_weighted_svd}, \methodname{} merges the retained expert updates in two steps.
  It first aligns the truncated bases to reduce residual directional conflict.
  It then restores the per-expert update scale before aggregating the aligned updates.

  \paragraph{Polar alignment.}
  The policy-shift-weighted truncation selects a policy-shift-aware output subspace for each expert independently.
  These subspaces can still overlap across experts, so direct summation can reintroduce directional interference.
  We reduce this overlap with the polar Procrustes projection~\citep{schonemann1966generalized, higham1986computing}.
  Here, $\mathrm{polar}(\mathbf{M})$ denotes the nearest column-orthonormal matrix to $\mathbf{M}$ in Frobenius norm.
  Let $\hat{\tv}_i^{(\ell)}=\mathbf{U}_i^{(\ell)}\bm{\Sigma}_i^{(\ell)}{\mathbf{V}_i^{(\ell)}}^\top$ be the compact SVD of the retained update, with $\mathbf{U}_i^{(\ell)} \in \R^{R \times k_{i,\ell}}$ and $\mathbf{V}_i^{(\ell)} \in \R^{C \times k_{i,\ell}}$.
  The columns of $\mathbf{U}_i^{(\ell)}$ span the same subspace as those of $\mathbf{U}_{i,\ell,k}$ from Eq.~\eqref{eq:u-from-y}.
  We concatenate the left and right bases across experts,
  \begin{equation*}
    \bar{\mathbf{U}}_\ell
    =
    [\mathbf{U}_1^{(\ell)} \mid \cdots \mid \mathbf{U}_N^{(\ell)}]
    \in \R^{R \times K_\ell},
    \qquad
    \bar{\mathbf{V}}_\ell
    =
    [\mathbf{V}_1^{(\ell)} \mid \cdots \mid \mathbf{V}_N^{(\ell)}]
    \in \R^{C \times K_\ell},
  \end{equation*}
  where $K_\ell=\sum_{i=1}^{N}k_{i,\ell}$ and $K_\ell \le \min(R,C)$.
  We satisfy this constraint with a shared energy-threshold adjustment (Appendix~\ref{app:algorithm}), which ensures that the polar projection is well defined.

  Following~\citet{gargiulo2025task}, we compute the corresponding polar frames $\hat{\mathbf{U}}_\ell \coloneqq \mathrm{polar}(\bar{\mathbf{U}}_\ell)$ and $\hat{\mathbf{V}}_\ell \coloneqq \mathrm{polar}(\bar{\mathbf{V}}_\ell)$.
  We partition $\hat{\mathbf{U}}_\ell$ and $\hat{\mathbf{V}}_\ell$ by the original expert block sizes and denote the resulting blocks by $\hat{\mathbf{U}}_\ell^{(i)} \in \R^{R \times k_{i,\ell}}$ and $\hat{\mathbf{V}}_\ell^{(i)} \in \R^{C \times k_{i,\ell}}$.
  The aligned expert update is
  \begin{equation}
    \tv_{\mathrm{align}, i}^{(\ell)}
    \;\coloneqq\;
    \hat{\mathbf{U}}_\ell^{(i)}
    \bm{\Sigma}_i^{(\ell)}
    \bigl(\hat{\mathbf{V}}_\ell^{(i)}\bigr)^\top .
    \label{eq:align}
  \end{equation}
  Because the columns of each polar frame are orthonormal, different expert blocks are mutually orthogonal after partitioning, i.e., $\langle \tv_{\mathrm{align}, i}^{(\ell)}, \tv_{\mathrm{align}, j}^{(\ell)} \rangle_\frob = 0$ for $i \ne j$.

  \paragraph{Energy renormalization.}
  After directional alignment, \methodname{} restores the per-expert update scale before summing the aligned updates.
  This step does not assume that discarded tail directions are recoverable from the retained subspace.
  Rather, it compensates for the norm shrinkage introduced by low-rank truncation, so experts or layers with more aggressive truncation are not systematically underweighted in the final sum.
  For each expert and layer, we use the $\epsilon$-stabilized coefficient $\beta_i^{(\ell)} \coloneqq \bigl\|\tv_i^{(\ell)}\bigr\|_\frob / (\bigl\|\tv_{\mathrm{align}, i}^{(\ell)}\bigr\|_\frob + \epsilon)$, where $\epsilon > 0$.
  This coefficient matches the aligned update to the original task-vector Frobenius scale.
  The merged layer is
  \begin{equation}
    \mathbf{W}_{\mathrm{merged}}^{(\ell)}
    =
    \mathbf{W}_{\mathrm{pre}}^{(\ell)}
    +
    \sum_{i=1}^{N}
    \beta_i^{(\ell)}
    \tv_{\mathrm{align}, i}^{(\ell)} .
    \label{eq:merged-weight}
  \end{equation}
  One-dimensional parameters, such as biases and normalization scales, are averaged across experts.

\section{Experimental Results}
\label{sec:experiments}

\subsection{Experimental setup}
\label{sec:setup}

We evaluate \methodname{} in two settings: a five-expert Qwen2.5-7B setting and a three-expert Qwen3-1.7B setting.
For Qwen2.5-7B, we use Qwen2.5-7B-Instruct~\citep{yang2024qwen25} as the shared base and merge five public RLVR expert checkpoints:
\texttt{ReasonFlux-Coder-7B}~\citep{wang2025co} for coding, \texttt{Qwen2.5-7B-Instruct-ToolRL-grpo-cold}~\citep{qian2025toolrl} for tool use, \texttt{RL-MemoryAgent-7B}~\citep{yu2025memagent} for long-context memory, \texttt{SPEAR-SearchQA-Qwen2.5-7B}~\citep{qin2025learn} for agentic search, and \texttt{LUFFY-Qwen-Instruct-7B}~\citep{yan2025learning} for math.
For Qwen3-1.7B~\citep{yang2025qwen3}, we merge three RLVR experts: two custom experts trained for instruction following and math using the VERL framework, and the publicly released Lucy~\citep{dao2025lucy} checkpoint for agentic search (URLs in Appendix~\ref{app:sources}).

We compare \methodname{} with a broad set of model merging baselines.
These include three representative parameter-level methods, namely Task Arithmetic~\citep{ilharco2022editing}, TIES~\citep{yadav2023ties}, and DARE~\citep{yu2024language}, and three spectral merging methods, namely TSV~\citep{gargiulo2025task}, STAR~\citep{lee2025star}, and Iso-CTS~\citep{marczak2025no}.
We further compare against RAM~\citep{yuan2026behavior} and its extension RAM+, two recent merging methods designed for RLVR experts.
The algorithmic details of these baselines are provided in Appendix~\ref{app:baselines}.
For our method, \methodG{} denotes the full-Gram output-perturbation variant described in Section~\ref{sec:activation_weighted_svd}, and \methodD{} denotes its diagonalized surrogate.
We describe the Qwen3-1.7B training recipe in Appendix~\ref{app:training_recipe}.
Appendix~\ref{app:exp_detail} details the evaluation protocols for LiveBench~\citep{white2024livebench}, LiveCodeBench~\citep{jain2024livecodebench}, BFCL~\citep{patil2025bfcl}, RULER~\citep{hsieh2024ruler}, IFEval~\citep{zhou2023instruction}, AIME24/25/26, and SimpleQA~\citep{wei2024measuring}.

\paragraph{Calibration and rank selection.}
We use $128$ calibration queries per expert in both model settings, disjoint from the evaluation benchmarks.
For Qwen2.5-7B, we use validation splits of CodeContests, ToolRL, and HotpotQA for Coding, Tool Use, and Memory, respectively, NQ-open validation for Search, and Hendrycks-MATH training samples for Math.
We generate rollouts with the shared base model and teacher-force the same tokens through the base and corresponding expert to obtain log-probability differences and expert linear-map input states.
Starting from the energy budget $\eta_E=0.9$, we lower a threshold shared across all experts and layers when needed to satisfy the polar-alignment constraint $\sum_i k_{i,\ell}\le\min(R,C)$ in every layer (Appendix~\ref{app:algorithm}).

\begin{table}[t!]
\centering
\caption{\textbf{Merging results on Qwen2.5-7B with five RLVR experts.}
We merge experts for coding, tool use, long-context memory, search, and math.
For Coding, we report the average of ACC and UT on LiveBench (LB) and LiveCodeBench (LCB).
For Tool Use, we report BFCL v4 Live and Non-Live AST scores.
For Memory, we report the average SubEM on RULER HotpotQA (7K, 14K) and SQuAD (32K, 64K) in the Recurrent setting.
For Search, we report SimpleQA ACC; for Math, we report AIME24/25/26 mean@8.
Avg. is the macro-average over the five task groups.
Within each block, \textbf{bold} marks the best score in each column; \colorbox{hlrow}{highlighted} rows indicate our methods.
}
\vspace{8pt}
\label{tab:main_result_n5}
\setlength{\tabcolsep}{3.5pt}
\scalebox{0.8}{
\begin{tabular}{@{}l cc cc c c ccc  c@{}}
\toprule
 & \multicolumn{2}{c}{Coding}
& \multicolumn{2}{c}{Tool Use}
& Memory
& Search
& \multicolumn{3}{c}{Math}
& \\
\cmidrule(lr){2-3} \cmidrule(lr){4-5} \cmidrule(lr){6-6} \cmidrule(lr){7-7} \cmidrule(lr){8-10}
Method
& LB & LCB
& Live & Non-Live
& avg
& SimpleQA
& AIME24 & AIME25 & AIME26
& Avg. \\
\cmidrule(lr){2-2} \cmidrule(lr){3-3} \cmidrule(lr){4-4} \cmidrule(lr){5-5} \cmidrule(lr){6-6} \cmidrule(lr){7-7} \cmidrule(lr){8-8} \cmidrule(lr){9-9} \cmidrule(lr){10-10}
& ACC/UT & ACC/UT
& AST & AST
& SubEM
& ACC
& mean@8 & mean@8 & mean@8
& \\
\midrule
\multicolumn{11}{@{}l}{\textit{Reference Models}} \\
Base
& 43.19 & 36.53
& 74.02 & 86.31
& 58.99
& 77.68
& 10.42 & 8.33 & 7.08
& 53.06 \\
Coding Expert
& \textbf{46.63} & \textbf{38.46}
& 73.80 & 86.44
& 58.20
& 73.82
& 12.92 & 8.33 & 6.25
& 52.77 \\
Tool Expert
& 42.28 & 36.04
& \textbf{77.05} & \textbf{88.06}
& 59.77
& 77.80
& 10.00 & 9.17 & 9.58
& 53.77 \\
Memory Expert
& 42.96 & 37.58
& 75.50 & 86.27
& \textbf{78.00}
& 74.32
& 9.58 & 5.83 & 7.50
& 56.22 \\
Search Expert
& 38.03 & 34.44
& 61.50 & 74.30
& 55.28
& \textbf{86.40}
& 10.83 & 7.08 & 7.50
& 50.86 \\
Math Expert
& 34.87 & 34.03
& 52.40 & 44.60
& 61.52
& 78.28
& \textbf{17.08} & \textbf{16.25} & \textbf{17.08}
& 47.91 \\
\midrule
\multicolumn{11}{@{}l}{\textit{Merging Methods}} \\
Task Arithmetic
& 43.48 & 37.66 & 75.90 & 83.70 & 65.23 & 72.19 & 12.92 & 9.17 & 8.33 & 53.59 \\
TIES
& 44.45 & 39.20 & 76.61 & 84.50 & 76.95 & 85.51 & 14.58 & 10.00 & 6.67 & 59.05 \\
DARE
& 44.92 & 40.19 & 63.80 & 78.79 & 79.69 & 82.95 & 12.92 & 12.50 & 9.17 & 57.61 \\
TSV
& 42.91 & 38.62 & 77.13 & 84.67 & 74.22 & 82.19 & 12.92 & 11.25 & 10.83 & 57.95 \\
STAR
& 44.43 & 39.00 & 77.40 & 85.21 & 72.66 & 80.08 & 12.92 & 10.83 & 9.58 & 57.38 \\
Iso-CTS
& 40.06 & 36.98 & 75.21 & 83.25 & 66.99 & 78.93 & 11.25 & 10.00 & 10.42 & 54.85 \\
RAM
& 44.37 & 38.04 & 77.57 & 85.33 & 71.29 & 81.26 & 13.33 & 9.58 & 12.08 & 57.37 \\
RAM+
& 42.03 & 37.88 & \textbf{77.65} & 85.42 & 73.44 & 79.88 & 13.75 & 10.00 & 7.08 & 57.02 \\
\rowcolor{hlrow}
\methodD{} (Ours)
& 45.41 & 40.50
& 75.72 & 84.25
& 82.23
& 86.18
& 15.83 & 12.92 & \textbf{13.33}
& 61.08 \\
\rowcolor{hlrow}
\methodG{} (Ours)
& \textbf{47.80} & \textbf{41.81}
& 75.65 & \textbf{86.44}
& \textbf{82.99}
& \textbf{86.20}
& \textbf{17.08} & \textbf{14.58} & \textbf{13.33}
& \textbf{62.01} \\
\bottomrule
\end{tabular}
}
\end{table}

\begin{table}[!t]
\centering
\caption{\textbf{Merging results on Qwen3-1.7B with three RLVR experts.}
We report ACC for IFEval and SimpleQA, and mean@8 for AIME24/25/26.
Avg. is the macro-average over the three task groups.
Our methods are averaged over three decoding seeds, and other rows are single runs.
Within each block, \textbf{bold} marks the best score in each column; \colorbox{hlrow}{highlighted} rows indicate our methods.}
\label{tab:main_17b}
\vspace{8pt}
\setlength{\tabcolsep}{16pt}
\scalebox{0.8}{
\begin{tabular}{@{}l c ccc c  c@{}}
\toprule
 & IF
& \multicolumn{3}{c}{Math}
& Search
& \\
\cmidrule(lr){2-2} \cmidrule(lr){3-5} \cmidrule(lr){6-6}
Method
& IFEval
& AIME24
& AIME25
& AIME26
& SimpleQA
& Avg. \\
\cmidrule(lr){2-2} \cmidrule(lr){3-3} \cmidrule(lr){4-4} \cmidrule(lr){5-5} \cmidrule(lr){6-6}
&  ACC
& mean@8
& mean@8
& mean@8
& ACC
& \\
\midrule
\multicolumn{7}{@{}l}{\textit{Reference Models}} \\
Base
& 60.79
& 47.50 & 36.25 & 32.90
& 71.28
& 56.98 \\
IF Expert
& \textbf{64.99}
& 48.75 & 35.83 & 35.83
& 75.62
& 60.25 \\

Math Expert
& 62.47
& \textbf{54.17} & \textbf{43.75} & \textbf{41.67}
& 71.40
& 60.13 \\

Search Expert (Lucy)
& 64.15
& 51.25 & 39.58 & 36.67
& \textbf{76.77}
& 61.14 \\

\midrule
\multicolumn{7}{@{}l}{\textit{Merging Methods}} \\

Task Arithmetic
& 64.39 & 51.67 & 38.33 & 37.50
& 76.15
& 61.01 \\

TIES
& 64.15 & 49.58 & 37.06 & 40.42
& 75.38
& 60.63 \\

DARE
& 66.31 & 52.08 & 38.33 & 37.50
& 75.54
& 61.50 \\

TSV
& 65.23 & 53.33 & 41.25 & 42.08
& 75.38
& 62.05 \\

STAR
& 65.71 & 51.25 & 38.75 & 38.75
& 76.43
& 61.69 \\

Iso-CTS
& 64.51 & 50.42 & 33.33 & 39.58
& 74.56
& 60.06 \\

RAM
& 65.83 & 51.67 & 37.50 & 39.17
& 72.37
& 60.33 \\

RAM+
& 64.99 & 54.17 & 40.83 & 41.67
& 76.03
& 62.19 \\

\rowcolor{hlrow}
\multicolumn{1}{@{}>{\columncolor{hlrow}[2pt][\tabcolsep]}l}
  {\methodD{} (Ours)}
& 67.31
& 57.08
& 41.67
& 43.33
& 77.46
& \multicolumn{1}{>{\columncolor{hlrow}[\tabcolsep][2pt]}c@{}}
  {64.04} \\

\rowcolor{hlrow}
\multicolumn{1}{@{}>{\columncolor{hlrow}[2pt][\tabcolsep]}l}
{\methodG{} (Ours)}
& \textbf{67.55}
& \textbf{57.36}
& \textbf{42.36}
& \textbf{45.50}
& \textbf{78.11}
& \multicolumn{1}{>{\columncolor{hlrow}[\tabcolsep][2pt]}c@{}}{\textbf{64.69}} \\

\bottomrule
\end{tabular}
}
\end{table}

\subsection{Model merging results}
\label{sec:main_results}

Tables~\ref{tab:main_result_n5} and~\ref{tab:main_17b} compare the task-level performance of individual experts and merged models in the five-expert Qwen2.5-7B setting and the three-expert Qwen3-1.7B setting, respectively.
\methodG{} achieves the highest macro-average among all merging methods on both base models.
It attains the best merged score on every Qwen3-1.7B metric and on every Qwen2.5-7B metric except BFCL Live AST.
Among the spectral baselines, TSV and STAR achieve strong Tool Use performance, but their gains do not transfer uniformly across tasks.
In particular, both methods suffer substantial degradation on Memory ($74.22$ and $72.66$ vs.\ $78.00$ for the Memory expert), indicating that strong performance in one expert task can come at the cost of another.
This imbalance is most pronounced on Memory tasks.
While most parameter-level and spectral baselines lose substantial long-context performance, \methodname{} preserves the memory expert's performance across all Memory metrics.
This suggests that \methodname{} better retains memory-relevant behavior than conventional merging methods.

\subsection{Analysis}
\label{sec:ablations}

\begin{figure}[t!]
\centering
\includegraphics[width=1.0\linewidth]{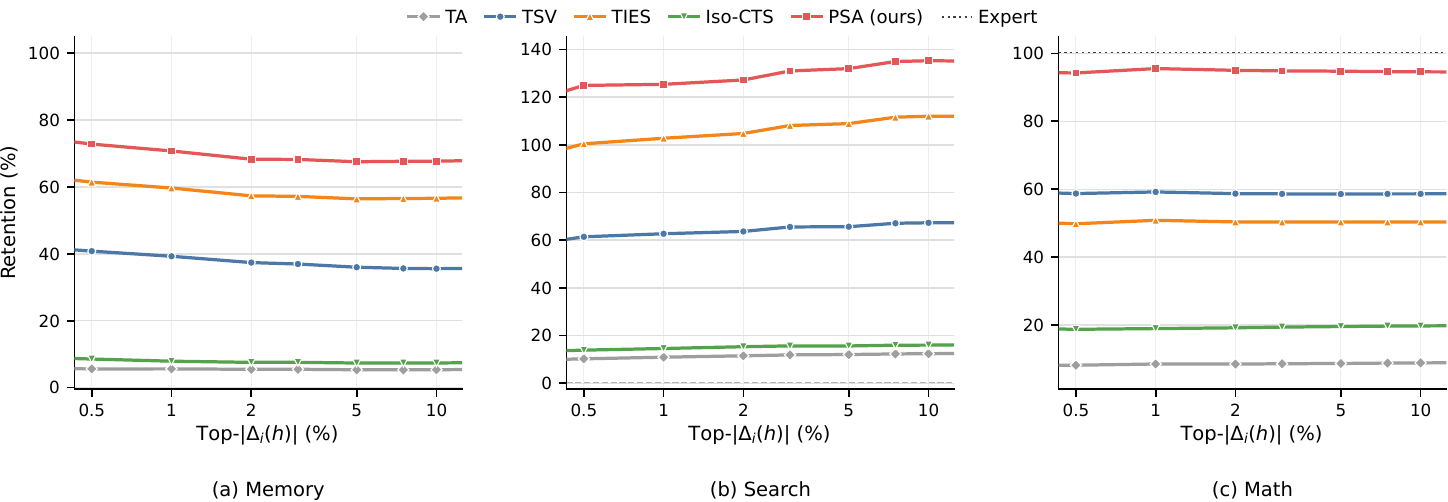}
\caption{
    \textbf{Preservation of expert policy shifts on tokens generated by the base model.}
    For Memory, Search, and Math, we generate rollouts with the base model and score each generated token under both the expert and the base model.
    We rank base-generated tokens by $|\Delta_i(h)|$ and retain those with the largest values at each plotted percentage.
    The y-axis reports how much of the expert's log-probability change is retained by the merged model on the same token set.
}
\label{fig:policy_shift_retention}
\end{figure}

\paragraph{Preservation of token-level policy shifts.}
We evaluate the retention of expert-induced log-probability changes on Memory, Search, and Math.
For each task, we rank base-generated tokens by the magnitude of the expert--base log-probability difference and compare retention across the selected token fractions.
Figure~\ref{fig:policy_shift_retention} shows that \methodname{} retains approximately 67--74\% of the expert shift on Memory, compared with 36--41\% for TSV and less than 10\% for Iso-CTS.
On Math, \methodname{} remains close to the expert reference at approximately 94--96\%, while TSV and TIES retain about 59\% and 50\%, respectively.
On Search, \methodname{} also achieves higher policy-shift retention than the compared baselines across all plotted token fractions.

\begin{table}[t!]
\centering
\caption{\textbf{Component analysis of \methodname{} on Qwen2.5-7B with five RLVR experts.}
We compare standard SVD with the proposed PS-SVD and progressively add cross-expert polar alignment (Polar) and per-expert energy renormalization (Renorm.) within each group.
Avg. is the macro-average over the available task groups.
\textbf{Bold} marks the best score in each column.
}
\vspace{8pt}
\label{tab:component_ablation}
\setlength{\tabcolsep}{6.3pt}
\scalebox{0.8}{
\begin{tabular}{@{}l c cc c c c  c@{}}
\toprule
 & Coding
& \multicolumn{2}{c}{Tool Use}
& Memory
& Search
& Math
& \\
\cmidrule(lr){2-2} \cmidrule(lr){3-4} \cmidrule(lr){5-5} \cmidrule(lr){6-6} \cmidrule(lr){7-7}
Method
& LB
& Live & Non-Live
& avg
& SimpleQA
& AIME26
& Avg. \\
\cmidrule(lr){2-2} \cmidrule(lr){3-3} \cmidrule(lr){4-4} \cmidrule(lr){5-5} \cmidrule(lr){6-6} \cmidrule(lr){7-7}
& ACC/UT
& AST & AST
& SubEM
& ACC
& mean@8
& \\
\midrule
(a) SVD
& 45.17
& 65.06 & 81.25
& 77.24
& 81.00 & 10.00
& 57.31 \\
(b) SVD + Polar
& 43.01
& 76.68 & 87.73
& 73.80
& 82.80 & 9.17
& 58.20 \\
(c) SVD + Polar + Renorm
& 43.26
& 76.46 & 87.21
& 76.56
& 83.00 & 10.83
& 59.10 \\
\addlinespace[3pt]
\hdashline
\addlinespace[3pt]
(d) PS-SVD
& 47.44
& 65.00 & 80.75
& {81.64}
& 83.20 & 11.67
& 59.36 \\
(e) PS-SVD + Polar
& 47.04
& \textbf{77.57} & \textbf{88.58}
& 79.58
& 83.60 & 11.25
& 60.91 \\
(f) PS-SVD + Polar + Renorm (\methodG{})
& \textbf{47.80}
& 75.65 & 86.44
& \textbf{82.99}
& \textbf{86.20} & \textbf{13.33}
& \textbf{62.27} \\
\bottomrule
\end{tabular}
}
\end{table}

\paragraph{Ablation study.}
Table~\ref{tab:component_ablation} presents a component-wise ablation of \methodG{} on Qwen2.5-7B by merging five RLVR-trained experts across coding, tool use, long-context memory, search, and math tasks.
We evaluate the individual and cumulative contributions of our key components: the proposed policy-shift-weighted output-perturbation truncation method (\textsc{PS-SVD}), cross-expert polar alignment (\textit{Polar}), and per-expert energy renormalization (\textit{Renorm.}).
Adding each component increases the macro-average in both groups, and the full configuration (f) achieves the best macro-average.
Replacing standard SVD with \textsc{PS-SVD} delivers a clear performance gain across all corresponding configurations (e.g., $+2.05$ points in the macro-average from (a) to (d) and $+3.17$ points from (c) to (f)).
This indicates that evaluating task-vector errors along input directions that occur at high-shift token prefixes effectively preserves critical RLVR expert behaviors during low-rank approximation.

\paragraph{Sensitivity to calibration data distribution.}
\label{para:calibration_sensitivity}

To test whether \methodname{} requires in-domain calibration data, we replace the default calibration sources described in Section~\ref{sec:setup} with disjoint, same-task public datasets.
We randomly sample $128$ queries per expert from APPS for coding, xLAM-60k for tool use, 2WikiMultihopQA for memory, MuSiQue for search, and GSM8K for math (URLs in Appendix~\ref{app:sources}).
As shown in Table~\ref{tab:calibration_sensitivity}, same-task proxy calibration lowers the macro-average from $62.01$ to $60.53$.
\methodname{} therefore benefits from calibration queries drawn from each expert's own RL training corpus.
Even with proxy calibration, it still exceeds the strongest merging baseline (TIES) in Table~\ref{tab:main_result_n5}.

\begin{table*}[t!]
\centering
\caption{
\textbf{Sensitivity of \methodname{} to the calibration data distribution on Qwen2.5-7B} ($N{=}5$ RLVR experts).
\textbf{In-domain}: the default expert-specific calibration sources in Section~\ref{sec:setup}.
\textbf{Same-task proxy}: public datasets disjoint from training and evaluation (APPS, xLAM-60k, 2WikiMultihopQA, MuSiQue, GSM8K).
Benchmarks and column ordering match Table~\ref{tab:main_result_n5}.
The \colorbox{hlrow}{highlighted} row indicates our default configuration.
}
\label{tab:calibration_sensitivity}
\setlength{\tabcolsep}{3.5pt}
\scalebox{0.8}{
\begin{tabular}{@{}l cc cc c c ccc c@{}}
\toprule
 & \multicolumn{2}{c}{Coding}
& \multicolumn{2}{c}{Tool Use}
& Memory
& Search
& \multicolumn{3}{c}{Math}
& \\
\cmidrule(lr){2-3} \cmidrule(lr){4-5} \cmidrule(lr){6-6} \cmidrule(lr){7-7} \cmidrule(lr){8-10}
Calibration
& LB & LCB
& Live & Non-Live
& avg
& SimpleQA
& AIME24 & AIME25 & AIME26
& Avg. \\
\cmidrule(lr){2-2} \cmidrule(lr){3-3} \cmidrule(lr){4-4} \cmidrule(lr){5-5} \cmidrule(lr){6-6} \cmidrule(lr){7-7} \cmidrule(lr){8-8} \cmidrule(lr){9-9} \cmidrule(lr){10-10}
& ACC/UT & ACC/UT
& AST & AST
& SubEM
& ACC
& mean@8 & mean@8 & mean@8
& \\
\midrule
Same-task proxy
& 45.22 & 39.91
& 74.46 & {85.04}
& 82.03
& 84.96
& 15.42 & {12.92} & 11.67
& 60.53 \\
\rowcolor{hlrow}
In-domain (\methodG{})
& \textbf{47.80} & \textbf{41.81}
& \textbf{75.65} & \textbf{86.44}
& \textbf{82.99}
& \textbf{86.20}
& \textbf{17.08} & \textbf{14.58} & \textbf{13.33}
& \textbf{62.01} \\
\bottomrule
\end{tabular}
}
\end{table*}

\paragraph{\methodD{} Ablation on Policy-Shift Diagonal Importance.}
\label{app:diagonal_ablation}

\methodD{} benefits from the coordinate-level weighting pattern induced by policy shifts.
To test whether diagonal reweighting alone can reproduce this gain, we replace the policy-shift diagonal $\mathbf{D}_{i,\ell}=\mathrm{diag}(\mathbf{G}_{i,\ell})$ with two controls: a range-matched random diagonal with entries sampled uniformly between each expert's minimum and maximum policy-shift weights, and a task-balanced Dirichlet diagonal that preserves task-level mass balance while randomizing the allocation across coordinates.
We keep the $\epsilon_0$ floor, weighted-energy truncation, polar alignment, and energy renormalization unchanged.
As shown in Table~\ref{tab:random_diag}, \methodD{} achieves an average score of $69.62$, whereas the random and task-balanced diagonals score $66.25$ and $67.43$, respectively, both below standard SVD.

\begin{table}[t!]
\centering
\caption{
\textbf{Ablation of policy-shift diagonal weights in \methodD{} on Qwen2.5-7B ($N=3$).}
Coding averages LiveBench ACC and UT; Tool averages BFCL Live and Non-Live; Memory averages HotpotQA SubEM at 7K and 14K.
Avg.\ is the mean across the three domains.
\methodD{}-Random results are averaged over three independent seeds, with the diagonal resampled for each seed.
}
\vspace{8pt}
\label{tab:random_diag}
\setlength{\tabcolsep}{12pt}
\scalebox{0.80}{
\begin{tabular}{@{}l cccc@{}}
\toprule
Method & Coding & Tool & Memory & Avg. \\
\midrule
Standard SVD ($\mathbf{D}{=}\mathbf{I}$)
& 45.88 & 82.45 & 77.35 & 68.56 \\
\methodD{}-\textbf{Random} (random diag.)
& $44.57$
& $80.88$
& $73.31$
& $66.25$ \\
\methodD{}-\textbf{Dir-bal} (task-balanced Dirichlet diag.)
& 43.60 & 82.50 & 76.17 & 67.43 \\
\methodD{}
& $\textbf{46.53}$
& $\textbf{82.64}$
& $\textbf{79.69}$
& $\textbf{69.62}$ \\
\bottomrule
\end{tabular}
}
\end{table}

\section{Related Work}
\label{sec:related}

\paragraph{Coordinate-wise merging}
Parameter-level merging methods operate directly on task vectors in weight space.
Task Arithmetic~\citep{ilharco2022editing} linearly adds task vectors, while TIES~\citep{yadav2023ties} and DARE~\citep{yu2024language} improve this recipe through sign resolution and stochastic sparsification, respectively.
Fisher Merging~\citep{matena2022merging}, RegMean~\citep{jin2022dataless}, and AdaMerging~\citep{yang2023adamerging} add data-dependent parameter weights or learned merge coefficients.
For RLVR checkpoints, RAM~\citep{yuan2026behavior} separates shared and task-specific parameters by magnitude-based masking and rescales the task-specific component.
These approaches remain element-wise or layer-wise, making it difficult to interpret which functional components are removed or preserved during merging.
This motivates subspace-level merging criteria that operate on structured components of the update.

\paragraph{Subspace-based spectral merging}

To obtain more interpretable and structured merge components, spectral merging methods decompose task vectors into low-rank subspaces before recombination.
TSV~\citep{gargiulo2025task} truncates each task vector with SVD and polar-aligns the retained bases.
CART~\citep{choi2024revisiting} separates mean and residual task directions, STAR~\citep{lee2025star} rescales truncated singular components, and Iso-CTS~\citep{marczak2025no} separates common and task-specific subspaces with isotropic spectra.
These methods align global task-vector geometry, but their subspaces are still selected by unweighted spectral energy.
\methodname{} reinterprets spectral merging for RLVR experts by constructing a policy-shift-weighted activation Gram matrix from high-shift tokens.
The resulting full-Gram objective selects subspaces that preserve the expert's layer-output perturbations on those tokens, rather than subspaces that only have large unweighted parameter energy.

\section{Conclusion}
\label{sec:conclusion}

We studied model merging for RLVR post-trained experts, where the goal is to consolidate complementary same-base checkpoints without multi-task RLVR training.
Our central observation is that such experts should not be merged solely based on global task-vector geometry.
Instead, spectral selection should prioritize layer-output perturbations at tokens with large absolute expert--base log-probability differences.
We proposed \methodname{}, a calibration-based spectral merging method that uses policy-shift-weighted input states of linear maps to select subspaces that preserve output perturbations.
The method then applies polar alignment and restores the Frobenius scales of the expert updates.
Across Qwen2.5-7B and Qwen3-1.7B expert sets, \methodname{} achieves the highest macro-average over representative parameter-level, spectral, and RLVR-specific baselines, showing that policy-shift-aware subspace selection is an effective principle for merging RLVR experts.

\paragraph{Limitations.}
\methodname{} requires calibration rollouts and performs best when the queries come from each expert's own RL training corpus.
Its gains are largest on Memory, whereas on Tool Use it is comparable to the strongest baselines.
Our experiments cover models up to 7B and up to five experts.
Polar alignment may also distort useful directions shared by experts whose updates overlap heavily, which we leave to future work.

\begin{ack}
This work was partly supported by the Institute of Information \& Communications Technology Planning \& Evaluation (IITP) grants [RS-2022-II220959 (No.2022-0-00959), (Part 2) Few-Shot Learning of Causal Inference in Vision and Language for Decision Making; RS-2026-25526850, High-Efficiency Neural Networks for Artificial General Intelligence (HERMES-Net); No.RS2021-II211343, Artificial Intelligence Graduate School Program (Seoul National University); No. RS-2024-00398353, Development of Countermeasure Technologies for Generative AI Security Threats; IITP-2026-RS-2023-00260091, 10\%, ITRC (Information Technology Research Center) support program; IITP-2026-RS-2020-II201819, 10\%, ICT Creative Consilience Program; IITP-2026-RS-2026-25616664, AI Star Fellowship Support Program] funded by the Korea government (MSIT), and by the National Research Foundation of Korea (NRF) grant funded by the Korea government (MSIT and MOE) (No. RS-2026-25522655; No. RS-2026-25500579).
\end{ack}

\bibliographystyle{plainnat}
\bibliography{references}
\clearpage
\appendix
\setcounter{section}{0}
\setcounter{table}{0}
\setcounter{figure}{0}

\renewcommand\thesection{\Alph{section}}
\renewcommand\thetable{\Alph{table}}
\renewcommand\thefigure{\Alph{figure}}

\title{
Merging RLVR-Trained Experts via \\
Policy-Shift-Guided Spectral Alignment \\[1em]
\large Supplementary Document
}

\maketitle

\noindent{\LARGE\bfseries Appendix}
\vspace{0.5em}

\noindent\textbf{Table of Contents}

\begin{tabular}{@{}p{1.0\linewidth} r@{}}
\toprule
\hyperref[app:algorithm]{\textbf{A. Algorithm: \methodname{}}} \dotfill & p.~\pageref{app:algorithm} \\[4pt]
\hyperref[app:incremental_merging]{\textbf{B. Incremental Merging}} \dotfill & p.~\pageref{app:incremental_merging} \\[4pt]
\hyperref[app:additional_analyses]{\textbf{C. Additional Analyses}} \dotfill & p.~\pageref{app:additional_analyses} \\
\quad \hyperref[app:cascade]{C.1. Expert-Prefix Cascade Attribution for Full Gram} \dotfill & p.~\pageref{app:cascade} \\
\quad \hyperref[app:policy_shift_analysis]{C.2. Token-Level Policy-Shift Analysis on RLVR-Training Calibration Data} \dotfill & p.~\pageref{app:policy_shift_analysis} \\
\quad \hyperref[app:nonshift_metric]{C.3. Policy-Shift Weighting versus Non-Policy-Shift Column Metrics} \dotfill & p.~\pageref{app:nonshift_metric} \\
\quad \hyperref[app:sensitivity]{C.4. Sensitivity to the Energy Budget and the Calibration Set} \dotfill & p.~\pageref{app:sensitivity} \\[4pt]
\hyperref[app:exp_detail]{\textbf{D. Experimental Details}} \dotfill & p.~\pageref{app:exp_detail} \\
\quad \hyperref[app:training_recipe]{D.1. Training Recipes for Qwen3-1.7B RLVR Experts} \dotfill & p.~\pageref{app:training_recipe} \\
\quad \hyperref[app:eval_detail]{D.2. Detailed Evaluation Protocols} \dotfill & p.~\pageref{app:eval_detail} \\
\qquad \hyperref[toc:a21]{D.2.1. Coding (LiveBench, LiveCodeBench)} \dotfill & p.~\pageref{toc:a21} \\
\qquad \hyperref[toc:a22]{D.2.2. Tool Use (BFCL v4)} \dotfill & p.~\pageref{toc:a22} \\
\qquad \hyperref[toc:a23]{D.2.3. Long-Context Memory (RULER)} \dotfill & p.~\pageref{toc:a23} \\
\qquad \hyperref[toc:a24]{D.2.4. Instruction Following (IFEval)} \dotfill & p.~\pageref{toc:a24} \\
\qquad \hyperref[toc:a25]{D.2.5. Mathematical Reasoning (AIME)} \dotfill & p.~\pageref{toc:a25} \\[4pt]
\qquad \hyperref[toc:a26]{D.2.6. Search (SimpleQA)} \dotfill & p.~\pageref{toc:a26} \\
\quad \hyperref[app:sources]{D.3. Model Checkpoints and Datasets} \dotfill & p.~\pageref{app:sources} \\[4pt]
\hyperref[app:baselines]{\textbf{E. Detailed Descriptions of Merging Baselines}} \dotfill & p.~\pageref{app:baselines} \\
\bottomrule
\end{tabular}

\newpage

\section{Algorithm: \methodname{}}
\label{app:algorithm}

Algorithm~\ref{alg:ktpolar} gives the full \methodname{} procedure.
The method runs in two offline phases.
\emph{Phase A} scores calibration tokens for each expert $i$ using $\alpha_i(h)=|\Delta_i(h)|$ and stores the corresponding expert layer inputs $\bm{z}_{i,\ell}(h)$.
\emph{Phase B} performs implicit full-Gram spectral truncation, polar alignment, and energy renormalization for each 2D weight matrix and averages 1D parameters across experts.
For an energy threshold $\eta$, let $k_{i,\ell}(\eta)$ be the smallest rank that preserves an $\eta$ fraction of the spectral energy of $\mathbf{Y}_{i,\ell}=\tv_i^{(\ell)}\mathbf{Z}_{q,i,\ell}^{\top}$.
Polar alignment requires $\sum_i k_{i,\ell}(\eta) \le \min(R, C)$ in every layer.
We enforce this constraint with a shared energy-threshold adjustment.
Starting from the energy budget $\eta_E \in (0, 1)$, we lower the threshold $\eta$ shared by all experts until the constraint holds in every layer.
Every expert therefore keeps the same fraction of its weighted spectral energy, and experts with slower spectral decay retain more directions.
We set $\eta_E = 0.9$ as the largest common budget that satisfies the constraint, rather than tuning it on downstream performance; Appendix~\ref{app:sensitivity} reports other budgets.

\begin{algorithm}[h]
\caption{\methodname{}}
\label{alg:ktpolar}
\SetAlgoLined
\KwIn{Pretrained $\thetapre$;\quad experts $\{\thetai\}_{i=1}^{N}$;\quad calibration queries $\mathcal{Q}_{\mathrm{cal}}$;\\
      \hspace{3.5em} energy budget $\eta_E$;\quad stability constant $\epsilon=10^{-12}$.}
\KwOut{Merged parameters $\bm{\theta}_{\mathrm{merged}}$.}
\BlankLine
\ForEach{expert $i$}{$\tv_i \gets \thetai - \thetapre$\;}
Roll out $\mathcal{Q}_{\mathrm{cal}}$ with $\thetapre$ to form sampled token instances $\mathcal{C}$\;
Teacher-force $\mathcal{C}$ through $\thetapre$ and $\{\thetai\}_{i=1}^{N}$ to obtain sampled-token probabilities and expert layer inputs $\bm{z}_{i,\ell}(h)$\;
\For{$i = 1, \ldots, N$}{
    Compute $\Delta_i(h)$ by Eq.~\eqref{eq:prelim-logprob-diff} and set $\alpha_i(h)\gets|\Delta_i(h)|$ for all $h\in\mathcal{C}$\;
}
\ForEach{2D weight matrix $\mathbf{W}^{(\ell)} \in \R^{R \times C}$}{
    \For{$i = 1, \ldots, N$}{
        $q_i(h) \gets \alpha_i(h)/\sum_{h'\in\mathcal{C}}\alpha_i(h')$ for all $h\in\mathcal{C}$\;
        Form $\mathbf{Y}_{i,\ell}=\tv_i^{(\ell)}\mathbf{Z}_{q,i,\ell}^{\top}$ by Eq.~\eqref{eq:implicit-output-matrix}\;
    }
}
$\eta \gets \max\{\eta' \le \eta_E : \sum_i k_{i,\ell}(\eta') \le \min(R,C)\ \forall \ell\}$ \tcp*{shared energy threshold}
\ForEach{2D weight matrix $\mathbf{W}^{(\ell)} \in \R^{R \times C}$}{
    \For{$i = 1, \ldots, N$}{
        $k_{i,\ell} \gets k_{i,\ell}(\eta)$;\quad $\mathbf{U}_{i,\ell,k} \gets \mathrm{TopLeftSVD}_{k_{i,\ell}}(\mathbf{Y}_{i,\ell})$\;
        $\hat{\tv}_i^{(\ell)} \gets \mathbf{U}_{i,\ell,k}\mathbf{U}_{i,\ell,k}^{\top}\tv_i^{(\ell)}$ \tcp*{Eq.~\eqref{eq:metric-cancellation}}
        $\mathbf{A}_{i,\ell}\gets \mathbf{U}_{i,\ell,k}^{\top}\tv_i^{(\ell)}$;\quad $(\mathbf{P}_{i,\ell}, \bm{\Sigma}_i^{(\ell)}, \mathbf{V}_i^{(\ell)}) \gets \mathrm{SVD}(\mathbf{A}_{i,\ell})$\;
        $\mathbf{U}_i^{(\ell)} \gets \mathbf{U}_{i,\ell,k}\mathbf{P}_{i,\ell}$\;
    }
    $\hat{\mathbf{U}}_\ell \gets \mathrm{polar}([\mathbf{U}_1^{(\ell)} \mid \cdots \mid \mathbf{U}_N^{(\ell)}])$;\quad $\hat{\mathbf{V}}_\ell \gets \mathrm{polar}([\mathbf{V}_1^{(\ell)} \mid \cdots \mid \mathbf{V}_N^{(\ell)}])$\;
    \For{$i = 1, \ldots, N$}{
        $\tv_{\mathrm{align}, i}^{(\ell)} \gets \hat{\mathbf{U}}_\ell^{(i)}\, \bm{\Sigma}_i^{(\ell)}\, (\hat{\mathbf{V}}_\ell^{(i)})^\top$ \tcp*{Eq.~\eqref{eq:align}}
        $\beta_i^{(\ell)} \gets \norm{\tv_i^{(\ell)}}_\frob / (\norm{\tv_{\mathrm{align},i}^{(\ell)}}_\frob + \epsilon)$ \tcp*{energy renorm}
    }
    $\mathbf{W}_{\mathrm{merged}}^{(\ell)} \gets \mathbf{W}_{\mathrm{pre}}^{(\ell)} + \sum_i \beta_i^{(\ell)} \tv_{\mathrm{align}, i}^{(\ell)}$ \tcp*{Eq.~\eqref{eq:merged-weight}}
}
\ForEach{1D parameter $p$}{
    $p_{\mathrm{merged}} \gets p_{\mathrm{pre}} + \tfrac{1}{N} \sum_i \tv_i[p]$\;
}
\Return $\bm{\theta}_{\mathrm{merged}}$\;
\end{algorithm}

\section{Incremental Merging}
\label{app:incremental_merging}

\noindent In practice, new RLVR experts may become available after a merged model has already been deployed, so we test whether an existing three-expert merge can be extended without rebuilding the merge from scratch.
Starting from each method's merged checkpoint for Coding, Tool, and Memory, we add the previously described Search and Math experts to obtain one five-expert model.
Since all five experts are post-trained from the same Qwen2.5-7B-Instruct base, the second-stage merge still operates in a shared parameter space.
For Stage 2 calibration, we use one $128$-query set for the existing three-task merged model and one $128$-query set for each newly added task, for $384$ ($128\times3$) calibration queries in total.

\noindent Table~\ref{tab:incremental_n5} reports task-group benchmarks for both stages of the incremental merge.
In Stage 1, \methodname{} outperforms every merging baseline in terms of the overall average score.
In Stage 2, after the Search and Math experts are added, \methodname{} again leads every merging baseline in terms of the overall average score, so its margin over the baselines is largely maintained.
This confirms that policy-shift-guided subspace selection remains effective when experts arrive incrementally rather than all at once, supporting its use in the more realistic setting where the expert pool grows over time.

\begin{table*}[!hb]
\centering
\caption{\textbf{Two-stage incremental merging on Qwen2.5-7B.}
(a) reports Stage 1 over Coding, Tool Use, and Memory.
(b) reports Stage 2 after adding Search and Math.
Both subtables use the same metric format.
Coding reports LB and LCB ACC/UT.
Tool Use reports BFCL Live and Non-Live AST.
Memory reports average RULER SubEM.
Stage 2 also reports SimpleQA ACC for Search and AIME24/25/26 mean@8 for Math.
Avg. is the macro-average over the task groups available in each subtable.
\textbf{Bold} marks the best score in each column, separately among the reference models and among the merged models; the \colorbox{hlrow}{highlighted} row indicates our method.}
\label{tab:incremental_n5}
\begin{subtable}{\textwidth}
\centering
\caption{Stage 1 over three tasks: Coding, Tool Use, and Memory.}
\label{tab:incremental_stage1_7b}
\setlength{\tabcolsep}{7.15pt}
\scalebox{0.8}{
\begin{tabular}{@{}l cccc cc cccc c@{}}
\toprule
 & \multicolumn{4}{c}{Coding}
& \multicolumn{2}{c}{Tool Use}
& \multicolumn{4}{c}{Memory (Recurrent)}
& \\
\cmidrule(lr){2-5}
\cmidrule(lr){6-7}
\cmidrule(lr){8-11}
Method & \multicolumn{2}{c}{LB}
& \multicolumn{2}{c}{LCB}
& Live
& Non-Live
& \multicolumn{2}{c}{HotpotQA}
& \multicolumn{2}{c}{SQuAD}
& Avg.\\
\cmidrule(lr){2-3}
\cmidrule(lr){4-5}
\cmidrule(lr){6-6}
\cmidrule(lr){7-7}
\cmidrule(lr){8-9}
\cmidrule(lr){10-11}
& ACC & UT
& ACC & UT
& AST
& AST
& 7K & 14K
& 32K & 64K
& \\
\midrule
\multicolumn{12}{@{}l}{\textit{Reference Models}} \\
Base
& 37.74 & 48.63 & 28.86 & 44.20
& 74.02 & 86.31
& 57.29 & 53.65 & 65.89 & 59.12
& 59.67 \\
Coding Expert
& \textbf{40.92} & \textbf{52.33} & \textbf{31.08} & \textbf{45.84}
& 73.80 & 86.44
& 58.33 & 52.08 & 64.58 & 57.81
& 60.29 \\
Tool Expert
& 36.28 & 48.28 & 28.50 & 43.58
& \textbf{77.05} & \textbf{88.06}
& 60.42 & 55.73 & 60.68 & 62.24
& 60.49 \\
Memory Expert
& 37.26 & 48.66 & 29.88 & 45.28
& 75.50 & 86.27
& \textbf{78.65} & \textbf{78.65} & \textbf{76.04} & \textbf{78.64}
& 66.38 \\
\midrule
\multicolumn{12}{@{}l}{\textit{Merging Baselines}} \\
Task Arithmetic
& 36.72 & 48.33 & 29.97 & 44.62
& 77.13 & 88.37
& 67.45 & 60.68 & 72.13 & 69.53
& 63.37 \\
TIES
& 38.09 & 49.66 & 31.57 & 46.35
& 76.46 & 88.62
& 74.74 & 75.52 & 76.07 & 76.27
& 66.54 \\
DARE
& 40.23 & 51.34 & \textbf{32.72} & 47.62
& 73.58 & 85.73
& 75.78 & 76.56 & 74.22 & 77.34
& 66.20 \\
TSV
& 38.74 & 50.00 & 31.50 & 46.55
& \textbf{77.28} & \textbf{88.75}
& 75.52 & 73.96 & 75.17 & 73.97
& 66.46 \\
STAR
& 39.01 & 50.10 & 31.65 & 46.91
& 75.72 & 88.23
& 75.78 & 73.55 & 73.44 & 74.22
& 66.05 \\
Iso-CTS
& 37.89 & 48.24 & 31.19 & 46.12
& 77.05 & 88.65
& 63.28 & 62.50 & 64.06 & 65.62
& 62.53 \\
RAM
& 39.26 & 50.36 & 31.24 & 46.79
& 76.31 & 88.08
& 73.70 & 76.82 & 72.63 & 75.52
& 66.26 \\
RAM+
& 37.70 & 49.89 & 31.46 & 47.14
& 76.09 & 88.17
& 76.56 & 76.56 & 74.30 & 74.22
& 66.36 \\
\midrule
\rowcolor{hlrow}
\methodG{} (Ours)
& \textbf{41.46} & \textbf{52.12} & 32.64 & \textbf{47.95}
& 76.83 & \textbf{88.75}
& \textbf{80.47} & \textbf{81.25} & \textbf{79.69} & \textbf{80.47}
& \textbf{68.93} \\
\bottomrule
\end{tabular}
}
\end{subtable}

\vspace{6pt}

\begin{subtable}{\textwidth}
\centering
\caption{Stage 2 over five tasks, adding Search and Math.}
\label{tab:incremental_stage2_7b}
\setlength{\tabcolsep}{4pt}
\scalebox{0.8}{
\begin{tabular}{@{}l cc cc c c ccc c@{}}
\toprule
 & \multicolumn{2}{c}{Coding}
& \multicolumn{2}{c}{Tool Use}
& Memory 
& Search
& \multicolumn{3}{c}{Math}
& \\
\cmidrule(lr){2-3} \cmidrule(lr){4-5} \cmidrule(lr){6-6} \cmidrule(lr){7-7} \cmidrule(lr){8-10}
Method
& LB & LCB
& Live & Non-Live
& avg
& SimpleQA
& AIME24 & AIME25 & AIME26
& Avg. \\
\cmidrule(lr){2-2} \cmidrule(lr){3-3} \cmidrule(lr){4-4} \cmidrule(lr){5-5} \cmidrule(lr){6-6} \cmidrule(lr){7-7} \cmidrule(lr){8-8} \cmidrule(lr){9-9} \cmidrule(lr){10-10}
& ACC/UT & ACC/UT
& AST & AST
& SubEM
& ACC
& mean@8 & mean@8 & mean@8
& \\
\midrule
\multicolumn{11}{@{}l}{\textit{Reference Models}} \\
Base
& 43.19 & 36.53
& 74.02 & 86.31
& 58.99
& 77.68
& 10.42 & 8.33 & 7.08
& 53.06 \\
Coding Expert
& \textbf{46.63} & \textbf{38.46}
& 73.80 & 86.44
& 58.20
& 73.82
& 12.92 & 8.33 & 6.25
& 52.77 \\
Tool Expert
& 42.28 & 36.04
& \textbf{77.05} & \textbf{88.06}
& 59.77
& 77.80
& 10.00 & 9.17 & 9.58
& 53.77 \\
Memory Expert
& 42.96 & 37.58
& 75.50 & 86.27
& \textbf{78.00}
& 74.32
& 9.58 & 5.83 & 7.50
& 56.22 \\
Search Expert
& 38.03 & 34.44
& 61.50 & 74.30
& 55.28
& \textbf{86.40}
& 10.83 & 7.08 & 7.50
& 50.86 \\
Math Expert
& 34.87 & 34.03
& 52.40 & 44.60
& 61.52
& 78.28
& \textbf{17.08} & \textbf{16.25} & \textbf{17.08}
& 47.91 \\
\midrule
\multicolumn{11}{@{}l}{\textit{Merging Baselines}} \\
Task Arithmetic
& 41.77 & 38.28 & 75.87 & 83.12 & 71.68 & 79.00 & 14.17 & 13.33 & 10.00 & 56.54 \\
TIES
& 43.88 & 38.14 & 75.72 & 86.77 & 78.71 & 81.80 & 15.00 & 7.50 & 8.33 & 58.61 \\
DARE
& 43.39 & 39.23 & 59.73 & 79.08 & 79.49 & 79.00 & 12.50 & 11.25 & 7.92 & 55.95 \\
TSV
& 39.47 & 35.93 & 77.13 & 87.71 & 74.61 & 82.00 & 14.17 & 12.08 & 11.25 & 57.85 \\
STAR
& 41.27 & 36.98 & 75.06 & 87.02 & 78.12 & 82.20 & 13.33 & 12.92 & 11.25 & 58.60 \\
Iso-CTS
& 41.79 & 36.79 & 73.13 & 85.54 & 64.65 & 76.40 & 11.67 & 9.58 & 7.08 & 53.82 \\
RAM
& 41.78 & 37.71 & \textbf{77.94} & 88.06 & 73.44 & 82.00 & 13.75 & 10.83 & 7.08 & 57.75 \\
RAM+
& 43.25 & 37.41 & 77.87 & \textbf{88.48} & 73.83 & 82.20 & 12.08 & 8.75 & 7.08 & 57.77 \\
\midrule
\rowcolor{hlrow}
\methodG{} (Ours)
& \textbf{45.73} & \textbf{40.07}
& 76.24 & 86.50
& \textbf{82.03}
& \textbf{85.00}
& \textbf{15.42} & \textbf{15.42} & \textbf{12.08}
& \textbf{61.12} \\
\bottomrule
\end{tabular}
}
\end{subtable}
\end{table*}

\section{Additional Analyses}
\label{app:additional_analyses}

\subsection{Expert-Prefix Cascade Attribution for Full Gram}
\label{app:cascade}

This ablation tests whether the full-Gram variant benefits from a layer-specific estimate of how each block contributes to the expert's next-token log-probability shift.
The shared-$q$ full Gram uses $q_i(h)=|\Delta_i(h)|$ for every layer, so a token receives the same importance weight in all blocks whenever the full expert changes its target-token log probability.
That shared weight is coarse because the final expert shift is produced by a sequence of blocks.
A block should receive high weight for a token only when adding that block moves the target-token log probability in the same direction as the full expert.
We therefore build an expert-prefix cascade that estimates a block-level marginal contribution before constructing the full Gram matrix.

For expert $i$ and prefix length $k$, the mixed model $M_i^{\le k}$ uses expert blocks $[0,k)$ and base blocks $[k,L)$, while keeping the base embedding, final norm, and language-model head.
For token $h$, we define the prefix shift as $\Delta_i^{\le k}(h)=\log p_{M_i^{\le k}}(v_h\mid v_{<h})-\log p_{\mathrm{base}}(v_h\mid v_{<h})$.
The marginal contribution of block $\ell$ is the difference between two adjacent prefixes, $a_{i,\ell}(h)=\Delta_i^{\le \ell+1}(h)-\Delta_i^{\le \ell}(h)$.
This difference measures how much the target-token log probability changes when block $\ell$ is added to the expert prefix.
We keep the part of this marginal contribution that agrees with the full expert shift, $c_{i,\ell}(h)=\max(0,\mathrm{sign}(\Delta_i(h))\,a_{i,\ell}(h))$, where $\Delta_i(h)=\log p_{\mathrm{expert}}(v_h\mid v_{<h})-\log p_{\mathrm{base}}(v_h\mid v_{<h})$.
The raw layer weight is approximately $|\Delta_i(h)|\,c_{i,\ell}(h)$ up to a numerical floor $\epsilon=10^{-8}$.
This procedure is not an inference-time cascade.
It is used only to assign layer-specific token weights for $\mathbf{G}_{i,\ell}=\sum_h q_{i,\ell}(h)\bm{z}_{i,\ell}(h)\bm{z}_{i,\ell}(h)^\top/\sum_h q_{i,\ell}(h)$, where $\bm{z}_{i,\ell}(h)$ is still collected from the expert forward pass.
The merge then uses the same cross-expert polar alignment and energy renormalization as the shared-$q$ full-Gram baseline.

\begin{table}[h]
\centering
\caption{\textbf{Shared-$q$ full Gram vs.\ expert-prefix cascade full Gram on Qwen2.5-7B with three RLVR experts.}
The column structure matches Stage~1 of Table~\ref{tab:incremental_n5}.
The shared-$q$ row reproduces the \methodG{} (Ours) numbers from Stage~1.
The \colorbox{hlrow}{highlighted} row uses layer-specific token weights from expert-prefix cascade attribution.
}
\vspace{8pt}
\label{tab:gram_cascade}
\setlength{\tabcolsep}{5.5pt}
\scalebox{0.8}{
\begin{tabular}{@{}l cccc cc cccc c@{}}
\toprule
 & \multicolumn{4}{c}{Coding}
& \multicolumn{2}{c}{Tool Use}
& \multicolumn{4}{c}{Memory (Recurrent)}
& \\
\cmidrule(lr){2-5}
\cmidrule(lr){6-7}
\cmidrule(lr){8-11}
Method & \multicolumn{2}{c}{LB}
& \multicolumn{2}{c}{LCB}
& Live
& Non-Live
& \multicolumn{2}{c}{HotpotQA}
& \multicolumn{2}{c}{SQuAD}
& Avg.\\
\cmidrule(lr){2-3}
\cmidrule(lr){4-5}
\cmidrule(lr){6-6}
\cmidrule(lr){7-7}
\cmidrule(lr){8-9}
\cmidrule(lr){10-11}
& ACC & UT
& ACC & UT
& AST
& AST
& 7K & 14K
& 32K & 64K
& \\
\midrule
\methodG{}-shared
& 41.46 & 52.12 & 32.64 & \textbf{47.95}
& \textbf{76.83} & \textbf{88.75}
& 80.47 & \textbf{81.25} & 79.69 & 80.47
& 68.93 \\
\rowcolor{hlrow}
\methodG{}-prefix
& \textbf{42.82} & \textbf{53.89} & \textbf{32.78} & 47.89
& 75.72 & 88.42
& \textbf{81.25} & 80.47 & \textbf{82.81} & \textbf{83.59}
& \textbf{69.48} \\
\bottomrule
\end{tabular}
}
\end{table}

Table~\ref{tab:gram_cascade} compares the shared-$q$ full Gram with the expert-prefix cascade full Gram in the three-expert setup (Coding, Tool Use, Memory).
The cascade variant outperforms the shared-$q$ variant on three of the four Coding metrics and three of the four Memory metrics.
It performs slightly worse on both Tool Use subtasks (BFCL Live and Non-Live).
The cascade attains a macro-average of $69.48$, compared with $68.93$ for the shared-$q$ variant, a gain of $0.55$.
Despite this gain, the cascade is substantially more expensive during Gram construction---for Qwen2.5-7B with $L{=}28$ blocks, it requires about $21{\times}$ more forward computation per expert.
Shared-$q$ therefore remains a reasonable cost--performance trade-off and is used as the default \methodG{} configuration in the main paper.

\subsection{Token-Level Policy-Shift Analysis on RLVR-Training Calibration Data}
\label{app:policy_shift_analysis}

\begin{figure}[!ht]
\centering
\includegraphics[width=\linewidth]{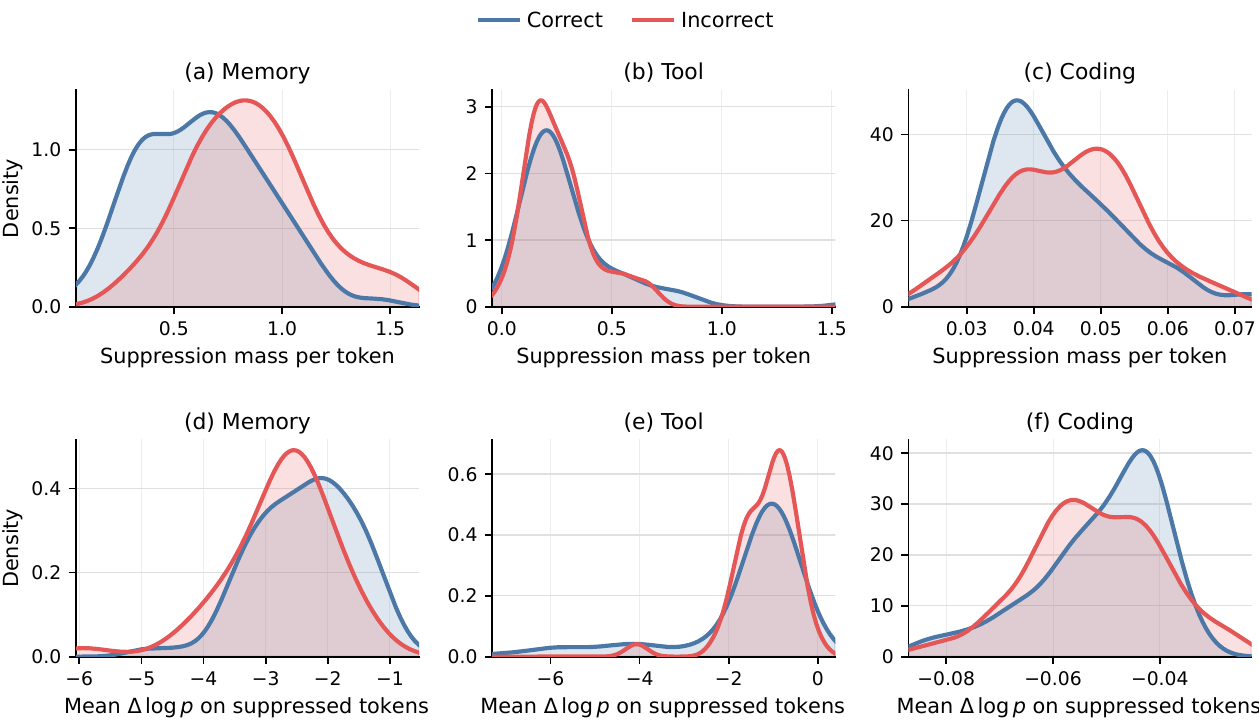}
\caption{
\textbf{Per-trajectory policy-shift statistics, split by correctness}
($n{=}128$ trajectories per task).
Top: suppression mass per token $m$.
Bottom: mean log-probability difference $\bar\Delta$ on suppressed tokens.
On memory tasks, incorrect trajectories show larger suppression mass and more negative $\bar\Delta$ than correct trajectories.
On tool-use and coding tasks, the two distributions largely overlap.
}
\label{fig:policy_shift_correctness_kde}
\end{figure}

We test whether the expert's suppression of base-sampled tokens differs between correct and incorrect trajectories on each expert's own training corpus.

We sample $n{=}128$ queries from the validation split of each expert's
training corpus
(CodeContests-train\footnote{\url{https://huggingface.co/datasets/Gen-Verse/CodeContests_train}},
ToolRL-train\footnote{\url{https://huggingface.co/datasets/emrecanacikgoz/ToolRL}},
HotpotQA-train-32K\footnote{\url{https://huggingface.co/datasets/BytedTsinghua-SIA/hotpotqa}}),
disjoint from the main evaluation benchmarks in
Section~\ref{sec:experiments} (no leakage).
For each query, we generate a rollout using Qwen2.5-7B-Instruct and teacher-force the resulting tokens under both the base model and the corresponding expert.
We compute the per-token gap $\Delta_i(h)$ using Eq.~\eqref{eq:prelim-logprob-diff}.
We call a token suppressed if the expert assigns it a lower log probability than the base model, i.e., $\Delta_i(h)<0$.
For a trajectory $y$ with $|y|$ generated tokens, let $\mathcal{S}_i(y)$ be its set of suppressed tokens.
We report the suppression mass per token $m = |y|^{-1}\sum_{h\in\mathcal{S}_i(y)}|\Delta_i(h)|$ and the mean log-probability difference on suppressed tokens $\bar\Delta = |\mathcal{S}_i(y)|^{-1}\sum_{h\in\mathcal{S}_i(y)}\Delta_i(h)$.
Trajectories are graded by SubEM (memory), AST match (tool use),
and execution match (coding).

\noindent Figure~\ref{fig:policy_shift_correctness_kde} shows that, on memory tasks, the expert suppresses base-sampled tokens more strongly on incorrect trajectories than on correct ones.
On tool-use and coding tasks, the two distributions largely overlap.
This memory-task result supports conditioning spectral truncation on activations at tokens with large policy shifts in memory-like tasks.

\subsection{Policy-Shift Weighting versus Non-Policy-Shift Column Metrics}
\label{app:nonshift_metric}

This analysis tests whether the gain of \methodD{} comes from the policy-shift weights or from column weighting in general.
We use the three-expert Qwen2.5-7B setting (Coding, Tool Use, Memory) of Table~\ref{tab:incremental_n5}(a).
All variants keep the \methodD{} pipeline and change only the token weight and the diagonal column metric used for truncation.
Uniform uses uniform token weights and the identity metric, so truncation reduces to standard SVD.
RegMean-style uses uniform token weights and the diagonal of the unweighted activation second moment, following RegMean~\citep{jin2022dataless}.
Fisher-diagonal uses uniform token weights and the empirical Fisher diagonal~\citep{matena2022merging}.
\methodD{} uses policy-shift token weights and the diagonal $\mathbf{D}_{i,\ell}$ from Eq.~\eqref{eq:bg-column-importance}.

Table~\ref{tab:nonshift_metric} shows that the RegMean-style diagonal is the strongest non-policy-shift metric, with an average of $67.39$.
Activation-weighted truncation errors are therefore a better criterion than raw parameter energy.
Replacing the uniform token weights with policy-shift weights raises the average further to $68.58$.
Policy-shift weighting thus adds a benefit beyond activation-based column weighting.

\begin{table}[h]
\centering
\caption{\textbf{Policy-shift weighting versus non-policy-shift column metrics on Qwen2.5-7B with three RLVR experts.}
All variants share truncation, polar alignment, and energy renormalization.
Coding averages LB and LCB ACC and UT, Tool averages BFCL Live and Non-Live AST, and Memory averages the four RULER SubEM scores of Table~\ref{tab:incremental_n5}(a).
Scores are mean $\pm$ standard deviation over three decoding seeds.
\textbf{Bold} marks the best score in each column.}
\vspace{6pt}
\label{tab:nonshift_metric}
\setlength{\tabcolsep}{5pt}
\scalebox{0.8}{
\begin{tabular}{@{}l l l cccc@{}}
\toprule
Variant & Token weight & Column metric & Coding & Tool & Memory & Avg. \\
\midrule
Uniform & uniform & identity
& $41.00{\scriptstyle\,\pm\,0.95}$ & $\mathbf{82.77}{\scriptstyle\,\pm\,0.04}$ & $77.15{\scriptstyle\,\pm\,0.90}$ & $66.97{\scriptstyle\,\pm\,0.44}$ \\
RegMean-style & uniform & activation diagonal
& $40.93{\scriptstyle\,\pm\,0.43}$ & $82.32{\scriptstyle\,\pm\,0.13}$ & $78.91{\scriptstyle\,\pm\,0.51}$ & $67.39{\scriptstyle\,\pm\,0.23}$ \\
Fisher-diagonal & uniform & Fisher diagonal
& $37.48{\scriptstyle\,\pm\,1.48}$ & $82.38{\scriptstyle\,\pm\,0.04}$ & $75.00{\scriptstyle\,\pm\,1.41}$ & $64.95{\scriptstyle\,\pm\,0.68}$ \\
\rowcolor{hlrow}
\methodD{} (Ours) & policy shift & $\mathbf{D}_{i,\ell}$ (Eq.~\eqref{eq:bg-column-importance})
& $\mathbf{43.42}{\scriptstyle\,\pm\,0.08}$ & $82.64{\scriptstyle\,\pm\,0.02}$ & $\mathbf{79.69}{\scriptstyle\,\pm\,0.19}$ & $\mathbf{68.58}{\scriptstyle\,\pm\,0.05}$ \\
\bottomrule
\end{tabular}
}
\end{table}

\subsection{Sensitivity to the Energy Budget and the Calibration Set}
\label{app:sensitivity}

Table~\ref{tab:sensitivity}(a) varies the energy budget $\eta_E$ of \methodD{} in the same three-expert setting.
The average changes by at most $0.82$ points over $\eta_E\in\{0.6,0.7,0.8,0.9\}$, and the default $\eta_E=0.9$ gives the best average.
Table~\ref{tab:sensitivity}(b) calibrates all three experts with one shared query set instead of expert-specific queries.
The shared set is either the union of the three task query sets or the task-agnostic Alpaca corpus~\citep{taori2023alpaca}.
Expert-specific calibration performs best, and both shared sets stay within $1.07$ points of its average.
The largest drop occurs on Memory with Alpaca calibration.

\begin{table}[h]
\centering
\caption{\textbf{Sensitivity of \methodD{} to the energy budget and the calibration set on Qwen2.5-7B with three RLVR experts.}
(a) uses the metrics of Table~\ref{tab:nonshift_metric}.
(b) uses the metrics of Table~\ref{tab:random_diag}, where Coding averages LiveBench ACC and UT and Memory averages HotpotQA SubEM at 7K and 14K.
\colorbox{hlrow}{Highlighted} rows indicate the default configuration.}
\label{tab:sensitivity}
\begin{subtable}{0.43\linewidth}
\centering
\caption{Energy budget $\eta_E$.}
\scalebox{0.8}{
\begin{tabular}{@{}c cccc@{}}
\toprule
$\eta_E$ & Coding & Tool & Memory & Avg. \\
\midrule
0.6 & 41.80 & 81.39 & 80.08 & 67.76 \\
0.7 & 42.63 & 81.70 & \textbf{80.47} & 68.27 \\
0.8 & 42.38 & 82.19 & \textbf{80.47} & 68.35 \\
\rowcolor{hlrow}
0.9 & \textbf{43.42} & \textbf{82.64} & 79.69 & \textbf{68.58} \\
\bottomrule
\end{tabular}
}
\end{subtable}
\hfill
\begin{subtable}{0.55\linewidth}
\centering
\caption{Calibration set.}
\scalebox{0.8}{
\begin{tabular}{@{}l cccc@{}}
\toprule
Calibration & Coding & Tool & Memory & Avg. \\
\midrule
Pooled task queries & 45.15 & 82.59 & 79.10 & 68.95 \\
Alpaca (task-agnostic) & 45.18 & 82.54 & 77.93 & 68.55 \\
\rowcolor{hlrow}
Expert-specific & \textbf{46.53} & \textbf{82.64} & \textbf{79.69} & \textbf{69.62} \\
\bottomrule
\end{tabular}
}
\end{subtable}
\end{table}

\section{Experimental Details}
\label{app:exp_detail}

\subsection{Training Recipes for Qwen3-1.7B RLVR Experts}
\label{app:training_recipe}

\subsubsection{Instruction-Following Reinforcement Learning (IF-RL)}

\paragraph{Training data and optimization pipeline.}

Our IF-RL training follows a simplified variant of the Nemotron-Cascade~\citep{wang2025nemotroncascade} training pipeline.
We use the publicly released RL instruction-following dataset\footnote{\url{https://huggingface.co/datasets/nvidia/Nemotron-Cascade-RL-Instruction-Following}}.
We train in a single stage on instruction constraints from the IFEval taxonomy using the GRPO~\citep{shao2024deepseekmath} objective function.
For a given prompt $q$ and a group of generated responses $\{o_i\}_{i=1}^{G}$, the reward for each response $o_i$ is defined as
\begin{equation}
    r_i = R_{\mathrm{IF}}(o_i),
\end{equation}
where $R_{\mathrm{IF}}(o_i) \in \{0, 1\}$ is a binary reward from a rule-based instruction-following verifier that evaluates whether the response satisfies all specified constraints.
Unlike Nemotron-Cascade, which combines $R_{\mathrm{IF}}$ with a sigmoid-scaled, group-normalized human preference reward $\hat{R}_{\mathrm{RM}}$ to preserve alignment capabilities from RLHF, we use $R_{\mathrm{IF}}$ as the sole reward signal without a reward model.
We apply dynamic filtering to ensure all prompts in each batch contribute effective gradients, stabilizing training throughout.
To further improve training stability, we perform both policy learning and rollout generation in FP16 precision, following \citet{qi2025defeating}.

\paragraph{Hyperparameters.}
We set the maximum response length to 8K tokens and use a batch size of 32 with 8 rollouts.
The policy is optimized using AdamW~\citep{loshchilov2017decoupled} with $\beta_1 = 0.9$, $\beta_2 = 0.95$, and a learning rate of $2 \times 10^{-6}$.
During rollout generation, we sample with a temperature of 0.6.

\subsubsection{Math RL}

\paragraph{Training data and optimization pipeline.}

For mathematical reasoning, we use the publicly released RL math dataset from Nemotron-Cascade\footnote{\url{https://huggingface.co/datasets/nvidia/Nemotron-Cascade-RL-Math}}.
Rewards are assigned strictly based on answer correctness.
The final answer is extracted from the \texttt{\textbackslash boxed\{\}} expression following the \texttt{</think>} token and verified using the AceMath~\citep{liu2025acemath} rule-based verifier.
Correct answers receive a reward of 1, and incorrect answers receive a reward of 0.
To prevent language mixing during the reasoning process, we apply a code-switching penalty by assigning a reward of $-1$ whenever tokens from a language different from the original prompt's language are detected in the reasoning chain.
Following \citet{wang2025nemotroncascade}, we adopt a two-stage training curriculum: the first stage sets the maximum response length to 24K tokens to stabilize the reasoning chain, and the second stage increases it to 32K tokens to accommodate longer reasoning traces.
We apply dynamic filtering~\citep{wang2025nemotroncascade} in the first stage to stabilize model accuracy during training.
Both policy learning and rollout generation are performed in FP16 precision, following \citet{qi2025defeating}.

\paragraph{Hyperparameters.}
We use a batch size of 64, sampling 8 responses per prompt with a temperature of 1.0 and a top-$p$ value of 0.95.
We adopt a learning rate of $1 \times 10^{-6}$ for stage 1 and $2 \times 10^{-6}$ for stage 2, using AdamW~\citep{loshchilov2017decoupled} with $\beta_1 = 0.9$ and $\beta_2 = 0.95$.
The entropy loss coefficient is set to 0, and the KL loss coefficient is set to 0.002 for training stability.

\subsection{Detailed Evaluation Protocols}
\label{app:eval_detail}

\subsubsection{Coding: LiveBench and LiveCodeBench}
\label{toc:a21}

\paragraph{LiveBench.}
We evaluate on the Coding category of LiveBench~\citep{white2024livebench},
a contamination-free benchmark updated monthly with problems released
strictly after the evaluation date cutoff.
Tasks include LCB Generation (derived from LiveCodeBench),
Code Completion, and Math Programming; all are graded by unit-test
execution with no LLM judge.

\paragraph{LiveCodeBench.}
LiveCodeBench~\citep{jain2024livecodebench} collects competitive programming
problems from LeetCode, Codeforces, and AtCoder published after a fixed
date cutoff to prevent contamination.
We use the Code Generation task, graded by executing model-generated
code in a sandboxed Python environment subject to a per-problem time
limit; a solution is correct only if all hidden test cases pass.

\paragraph{Shared configuration.}
We use the same evaluation setup for both benchmarks.
We use sampling-based decoding with temperature$=1.0$, top-$p$=0.95,
and top-$k$ disabled, generating $k{=}16$ samples per problem with
\texttt{max\_tokens}$=10{,}000$.
We report two metrics, each averaged over the $16$ samples per problem.
ACC is the fraction of problems whose generated program passes all unit tests, which equals the unbiased pass@1 estimate~\citep{chen2021evaluating}.
UT is the fraction of individual unit tests that the generated program passes.
Table columns labeled ACC/UT report the mean of ACC and UT.
All evaluations are zero-shot.
The system prompt is fixed to
\texttt{``You are a helpful assistant help user solve problems.''}
and the user prompt instructs the model to reason prior to writing code,
with \texttt{input()} and \texttt{print()} required for I/O.

\subsubsection{Tool Use: BFCL v4}
\label{toc:a22}

We evaluate function-calling ability using the Berkeley Function-Calling
Leaderboard v4 (BFCL v4)~\citep{patil2025bfcl}.
Scoring follows the BFCL AST-based protocol, which verifies function names, argument names, values, and types against reference parses.
The full category breakdown and per-category weights used to compute
the Live and Non-Live scores are shown in Table~\ref{tab:bfcl_categories}.
The Live score is the average over all four Live subcategories, weighted by their instance counts (total: 1,351).
The Non-Live score is the unweighted average over its four top-level categories (total: 1,150).

\begin{table}[h]
\centering
\caption{BFCL v4 category hierarchy and weights used to compute
Live and Non-Live accuracy scores.}
\label{tab:bfcl_categories}
\setlength{\tabcolsep}{6pt}
\renewcommand{\arraystretch}{1.3}
\scalebox{0.8}{
\begin{tabular}{@{} l l l c r @{}}
\toprule
\textbf{Split} & \textbf{Category} & \textbf{Subcategory (metric)} & \textbf{\# Inst.} & \textbf{Weight} \\
\midrule
\multirow{4}{*}{\shortstack[c]{\textbf{Live}\\(Weighted,\\total 1{,}351)}}
  & Simple        & Live Simple AST         & 258  & $258/1351 \approx 19.1\%$ \\
\arrayrulecolor{rowsep}\cline{2-5}\arrayrulecolor{black}
  & Multiple      & Live Multiple AST       & 1053 & $1053/1351 \approx 78.0\%$ \\
\arrayrulecolor{rowsep}\cline{2-5}\arrayrulecolor{black}
  & Parallel      & Live Parallel AST       & 16   & $16/1351 \approx 1.2\%$ \\
\arrayrulecolor{rowsep}\cline{2-5}\arrayrulecolor{black}
  & Para.\ Multi. & Live Para.\ Multi.\ AST & 24   & $24/1351 \approx 1.8\%$ \\
\midrule
\multirow{6}{*}{\shortstack[c]{\textbf{Non-Live}\\(Unweighted,\\total 1{,}150)}}
  & \multirow{3}{*}{\shortstack[l]{Simple\\(avg.\ of 3,\\$=550$)}}
                  & Python Simple AST       & 400  & \multirow{3}{*}{$1/4 = 25\%$} \\
\arrayrulecolor{rowsep}\cline{3-4}\arrayrulecolor{black}
  &               & Java Simple AST         & 100  & \\
\arrayrulecolor{rowsep}\cline{3-4}\arrayrulecolor{black}
  &               & JavaScript Simple AST   & 50   & \\
\arrayrulecolor{rowsep}\cline{2-5}\arrayrulecolor{black}
  & Multiple      & Multiple AST            & 200  & $1/4 = 25\%$ \\
\arrayrulecolor{rowsep}\cline{2-5}\arrayrulecolor{black}
  & Parallel      & Parallel AST            & 200  & $1/4 = 25\%$ \\
\arrayrulecolor{rowsep}\cline{2-5}\arrayrulecolor{black}
  & Para.\ Multi. & Para.\ Multi.\ AST      & 200  & $1/4 = 25\%$ \\
\bottomrule
\end{tabular}
}
\end{table}

\subsubsection{Long-Context Memory: RULER}
\label{toc:a23}

We assess long-context memory retention using the HotpotQA and SQuAD
QA subtasks of RULER~\citep{hsieh2024ruler}.
HotpotQA requires multi-hop reasoning, while SQuAD targets single-hop retrieval.
Both are evaluated over long contexts padded with distractors.
Distractor counts scale with context length: 50 at 7K, 100 at 14K,
200 at 32K, and 400 at 64K tokens.
Correctness is determined by substring exact match
(\texttt{judge\_sub\_em}).
Decoding uses sampling with temperature$=0.7$, top-$p$=0.95, and
\texttt{max\_tokens}$=10{,}000$, with \texttt{max\_input\_tokens} capped
at 120K tokens.
All evaluations are zero-shot; the system prompt is applied via the
tokenizer chat template.

\subsubsection{Instruction Following: IFEval}
\label{toc:a24}

IFEval~\citep{zhou2023instruction} consists of 541 prompts with 834
verifiable instructions across 25 categories including keyword
constraints, length limits, formatting requirements, and stylistic
conditions.
Evaluation is fully rule-based without any LLM judge.
We use greedy decoding (temperature$=0.0$) with
\texttt{max\_tokens}$=2{,}048$ and \texttt{max\_model\_length}$=8{,}192$.
The system prompt is applied via the tokenizer chat template.
We report instruction-level strict accuracy (ACC), the fraction of the 834 instructions that the response satisfies under strict rule-based checking.

\subsubsection{Mathematical Reasoning: AIME24, AIME25, and AIME26}
\label{toc:a25}

\paragraph{AIME 2024.}
We evaluate on AIME I and II from 2024 (30 problems in total).\footnote{\url{https://artofproblemsolving.com/wiki/index.php/2024_AIME_I},
\url{https://artofproblemsolving.com/wiki/index.php/2024_AIME_II}}
All problems require an exact integer answer in the range 0--999.
We generate $n{=}8$ samples per problem with temperature$=0.6$,
top-$p$=0.95, top-$k$ disabled, and \texttt{max\_new\_tokens}$=34{,}816$.
We report mean@8.
Note that AIME 2024 problems may overlap with some models' pretraining
data; we therefore also report AIME 2025 and AIME 2026 results below.

\paragraph{AIME 2025.}
AIME 2025\footnote{\url{https://artofproblemsolving.com/wiki/index.php/2025_AIME_I},
\url{https://artofproblemsolving.com/wiki/index.php/2025_AIME_II}}
follows the same problem format as AIME 2024.
We generate $n{=}8$ samples with \texttt{max\_new\_tokens}$=34{,}816$
and report mean@8.

\paragraph{AIME 2026.}
AIME 2026\footnote{\url{https://artofproblemsolving.com/wiki/index.php/2026_AIME_I},
\url{https://artofproblemsolving.com/wiki/index.php/2026_AIME_II}}
follows the same problem format as AIME 2024 and AIME 2025, providing
the most recent and least contamination-prone evaluation of
mathematical reasoning.
We generate $n{=}8$ samples with \texttt{max\_new\_tokens}$=34{,}816$
and report mean@8.

\subsubsection{Search: SimpleQA}
\label{toc:a26}

We evaluate on SimpleQA~\citep{wei2024measuring} using a fixed 500-question
subsample (deterministic, identical across all models).
The model acts as a tool-using agent with \texttt{search} (Google Serper) and \texttt{fetch\_url} (Crawl4AI) tools for up to 6 tool-loop steps.
Responses are graded by GPT-4o-mini using the official grading prompt.
Questions whose tool loop fails are excluded from the ACC denominator, so the number of graded questions can differ slightly across models.
We sample with temperature$=0.7$ and \texttt{max\_tokens}$=4{,}096$,
and report accuracy (ACC).

\subsection{Model Checkpoints and Datasets}
\label{app:sources}

Table~\ref{tab:sources} lists the checkpoints, training framework, and calibration datasets used in Section~\ref{sec:experiments}.

\begin{table}[h]
\centering
\caption{Sources of the checkpoints, training framework, and same-task proxy calibration datasets.}
\label{tab:sources}
\footnotesize
\setlength{\tabcolsep}{5pt}
\begin{tabular}{@{}l l@{}}
\toprule
Role & URL \\
\midrule
\multicolumn{2}{@{}l}{\textit{Qwen2.5-7B checkpoints}} \\
Base & \url{https://huggingface.co/Qwen/Qwen2.5-7B-Instruct} \\
Coding & \url{https://huggingface.co/Gen-Verse/ReasonFlux-Coder-7B} \\
Tool use & \url{https://huggingface.co/emrgnt-cmplxty/Qwen2.5-7B-Instruct-ToolRL-grpo-cold} \\
Memory & \url{https://huggingface.co/BytedTsinghua-SIA/RL-MemoryAgent-7B} \\
Search & \url{https://huggingface.co/yolay/SPEAR-SearchQA-Qwen2.5-7B} \\
Math & \url{https://huggingface.co/Elliott/LUFFY-Qwen-Instruct-7B} \\
\midrule
\multicolumn{2}{@{}l}{\textit{Qwen3-1.7B checkpoints and training framework}} \\
Base & \url{https://huggingface.co/Qwen/Qwen3-1.7B} \\
Search & \url{https://huggingface.co/Menlo/Lucy} \\
RL training & \url{https://github.com/verl-project/verl} \\
\midrule
\multicolumn{2}{@{}l}{\textit{Same-task proxy calibration datasets (Table~\ref{tab:calibration_sensitivity})}} \\
Coding & \url{https://huggingface.co/datasets/codeparrot/apps} \\
Tool use & \url{https://huggingface.co/datasets/Salesforce/xlam-function-calling-60k} \\
Memory & \url{https://huggingface.co/datasets/voidful/2WikiMultihopQA} \\
Search & \url{https://huggingface.co/datasets/StonyBrookNLP/musique} \\
Math & \url{https://huggingface.co/datasets/openai/gsm8k} \\
\bottomrule
\end{tabular}
\end{table}

\section{Detailed Descriptions of Merging Baselines}
\label{app:baselines}

This section provides detailed descriptions of all merging baselines used in our evaluation.

\begin{itemize}[label=\textbullet, itemsep=5pt]

    \item \textbf{Task Arithmetic}~\citep{ilharco2022editing} (ICLR 2023) constructs each task vector as the difference between fine-tuned and pretrained weights and combines them via uniform scalar-weighted summation, requiring no additional information beyond the model checkpoints.

    \item \textbf{TIES}~\citep{yadav2023ties} (NeurIPS 2023) reduces parameter interference in three steps: trimming low-magnitude entries of each task vector, electing a consensus sign for each parameter, and averaging only those entries that agree with the elected sign.

    \item \textbf{DARE}~\citep{yu2024language} (ICML 2024) operates in the parameter space by applying a high-sparsity Bernoulli mask (e.g., 90\% drop rate) to task vectors and rescaling surviving weights to preserve expected values before merging.

    \item \textbf{TSV}~\citep{gargiulo2025task} (CVPR 2025) extracts the top-$k$ singular components of each task vector and applies polar decomposition to the concatenated singular bases, orthogonalizing task subspaces to reduce directional interference within the low-rank approximation.

    \item \textbf{STAR}~\citep{lee2025star} (NAACL 2025) denoises individual task vectors by truncating small singular components and rescaling the survivors to restore the per-expert nuclear norm.

    \item \textbf{Iso-CTS}~\citep{marczak2025no} (ICML 2025) decomposes task vectors into common and task-specific subspaces, flattening the singular value spectrum within each subspace to its mean and discarding the original spectral energy distribution.

    \item \textbf{RAM}~\citep{yuan2026behavior} (arXiv 2026) disentangles shared and task-specific parameter updates in RL-trained agents, averaging the shared component while preserving and rescaling the task-specific component to counteract the signal dilution that arises when sparse RL updates are uniformly averaged.

    \item \textbf{RAM+}~\citep{yuan2026behavior} (arXiv 2026) extends RAM by introducing an additional \texttt{rescale\_factor} hyperparameter that amplifies task-specific (non-overlapping) parameters in proportion to each expert's overlap ratio, preventing unique RL behaviors from being diluted during merging.

\end{itemize}

\paragraph{Relation to multi-teacher on-policy distillation.}
Multi-teacher on-policy distillation (OPD), used in DeepSeek-V4~\citep{deepseekai2026deepseekv4}, trains a single student on its own rollouts to match several domain-expert teachers.
OPD therefore treats expert behavior as an optimization target and requires gradient-based retraining of the student.
\methodname{} addresses a different regime: it merges existing same-base checkpoints without retraining and uses expert behavior only to select which task-vector subspaces to preserve.

\end{document}